\documentclass[a4paper,USenglish]{lipics-v2021}

\hideLIPIcs
\nolinenumbers

\theoremstyle{plain}
\makeatletter
\providecommand{\IfClassLoadedTF}[1]{%
  \expandafter\ifx\csname ver@#1.cls\endcsname\relax
    \expandafter\@secondoftwo
  \else
    \expandafter\@firstoftwo
  \fi}
\makeatother
\usepackage{accsupp}
\usepackage{mathtools}
\usepackage{tabularx}
\usepackage{algorithm}
\usepackage{placeins}
\usepackage{needspace}
\usepackage[noend]{algorithmic}

\newenvironment{withprobability}[1]
  {\STATE \textbf{with probability} #1:\begin{ALC@g}}
  {\end{ALC@g}}
\usepackage{tikz}
\usetikzlibrary{decorations.pathreplacing}
\hypersetup{pdftitle={Towards a Faster FPRAS for \#CFG},pdfsubject={Approximate counting for context-free grammars},bookmarksnumbered=true}

\newcommand*{\leanrepo}{https://github.com/meelgroup/cfg_formalization/blob/ac0bd48b0d79b76491570909f8d5d22041d01b0d}
\newcommand*{\leanlogo}{\begin{tikzpicture}[x=1.42ex,y=1.42ex,line width=0.42pt,baseline=0pt]
 \useasboundingbox (-0.12,0) rectangle (3.22,1);
 \draw (0,1)--(0,0)--(1.299,0)--(1.299,1)--(0.657,1) (0.657,0.5)--(1.299,0.5)
  (1.299,1)--(1.788,0)--(2.278,1) (1.539,0.5)--(2.033,0.5)
  (2.278,0)--(2.278,1)--(3.101,0)--(3.101,1);
\end{tikzpicture}}
\makeatletter
\newcommand*{\leandecl}[3]{\@namedef{lean@#1}{#2\#L#3}}
\newcommand*{\leanref}[1]{\href{\leanrepo/\@nameuse{lean@#1}}{\leanlogo}}
\newtheorem*{repeatedtheorem}{\repeatname}
\newcommand*{\rep@begin}[1]{\@ifundefined{lean@#1}{\begin{repeatedtheorem}}%
  {\begin{repeatedtheorem}[\leanref{#1}]}}

\makeatother
\leandecl{thm:main-new}{CFG/Model/Theorem.lean}{94}
\leandecl{lem:mutation-new}{CFG/Analysis/Mutation.lean}{15}
\leandecl{lem:tree-shape-new}{CFG/Analysis/Accuracy.lean}{9516}
\leandecl{lem:count-success-new}{CFG/Analysis/Accuracy.lean}{23468}
\leandecl{lem:budgets-new}{CFG/Analysis/Accuracy.lean}{23364}
\leandecl{lem:unbiased-atoms-new}{CFG/Analysis/UnbiasedAtoms.lean}{374}
\leandecl{lem:canonical-filter-new}{CFG/Analysis/MembershipCosts.lean}{114}
\leandecl{lem:second-moment-step}{CFG/Analysis/SecondMomentRecursion.lean}{21}
\leandecl{lem:common-forests}{CFG/Analysis/Accuracy.lean}{21425}
\leandecl{lem:joint-block-new}{CFG/Analysis/StateMoments.lean}{106}
\leandecl{lem:fresh-work}{CFG/Analysis/FreshWork.lean}{95}
\leandecl{lem:first-scale-over-budget}{CFG/Analysis/Accuracy.lean}{16381}
\theoremstyle{definition}
\newtheorem{problem}{Problem}

\newcommand{\Ex}{\textsf{E}}
\newcommand{\Va}{\textsf{Var}}
\newcommand{\Prb}{\textsf{Pr}}
\newcommand{\sample}{\mathsf{sample}}
\newcommand{\round}{\mathsf{round}}
\newcommand{\Decomp}{\mathsf{Dec}}
\newcommand{\derives}[1]{\overset{#1}{\Rightarrow}}
\newcommand{\tree}{\mathit{tree}}
\newcommand{\median}{\mathsf{median}}
\newcommand{\approxCFGcore}{\textup{\textsf{countCFGcore}}}
\newcommand{\approxCFG}{\textup{\textsf{countCFG}}}

\title{Towards a Faster FPRAS for \#CFG}

\author{Jialiang Sun}{University of Toronto, Toronto, Canada}{sjl@cs.toronto.edu}{}{}
\author{Kuldeep Meel}{University of Toronto, Toronto, Canada}{meel@cs.toronto.edu}{}{}
\authorrunning{J. Sun and K. Meel}
\Copyright{Jialiang Sun and Kuldeep Meel}

\begin{document}
\maketitle

\begin{abstract}
\#CFG is the problem of counting the distinct strings of length \(n\) generated by a context-free
grammar (CFG). It is  \#P-complete and fundamentally challenging in formal language theory, with various applications in verification, databases and software testing. The first fully polynomial-time randomized approximation
scheme (FPRAS) for \#CFG, by Meel and de Colnet~\cite{MC26CFG}, reduces \#CFG to counting distinct monomials in a homogeneous multilinear \((+,\times)\)-program
and applies a costly depth reduction to this program to control estimation errors. However, this approach is impractical due to its time complexity of \(O(g^{14}n^{57}\varepsilon^{-4}\log_2(\delta^{-1}))\) for a grammar of size \(g\) in Chomsky normal form, relative error \(\varepsilon\) and failure probability \(\delta\). In this paper, we propose a significantly faster FPRAS for \#CFG with a time complexity of \(O\!\left(g^2n^5\varepsilon^{-2}\log_2(\delta^{-1})\right)\) by
directly exploiting the CFG structure and applying adaptive sampling rates to different strings. The Lean 4 formalization of this paper is available at \href{https://github.com/meelgroup/cfg_formalization}{https://github.com/meelgroup/cfg\_formalization}.
\end{abstract}

\section{Introduction}\label{sec:introduction}

We study the following counting problem for context-free grammars (CFGs).

\begin{problem}[\#CFG]
Given a CFG \(G\) over an alphabet \(\Sigma\) and an integer \(n\) in unary, compute \(|L_n(G)|\), where \(L(G)\) is the language
generated by \(G\) and \(L_n(G)=L(G)\cap\Sigma^n\).
\end{problem}

This problem has wide applications in databases, information retrieval and program analysis.

\subparagraph*{Observable traces.}
A program analyst may want to count the distinct traces of length \(n\) that can arise
when a recursive program violates a specification. Let \(A\) be a visibly pushdown
automaton (VPA) that recognizes the violating executions. Each event \((a,t)\) consists
of a label \(a\in\Sigma\) and a tag \(t\) indicating a call, a return, or an internal action.
For an execution \(u=(a_1,t_1)\cdots(a_m,t_m)\), the log records only the sequence of
labels \(h(u)=a_1\cdots a_m\).  Converting the VPA to a CFG and replacing each terminal \((a,t)\)
by \(a\) gives a grammar \(G\) with \(L(G)=h(L(A))\)~\cite{AlurM09}. Thus the number of distinct traces
of length \(n\) is \(\lvert h(L(A))\cap\Sigma^n\rvert=\lvert L_n(G)\rvert\). 

\subparagraph*{Document extraction.}
A user may want to know how many distinct outputs an extraction query returns on a
document before inspecting them individually~\cite{DoleschalBKM21}. An annotated grammar
specifies such a query by marking selected positions in the document. Equivalently, a
pushdown annotator can produce the same outputs~\cite{AmarilliJMR22}. For a document \(w\)
of length \(n\), intersect the grammar's language with the regular language of annotated
strings that spell \(w\) when their annotations are erased, giving a CFG \(G_w\).
Since \(w\) fixes the letters and each output fixes the marked positions and their annotations,
the number of distinct outputs is \(|L_n(G_w)|\). 

\subparagraph*{Factorized relations.}
A SQL database query engine may need to count the distinct tuples that remain after projecting a join
result without materializing the full join~\cite{OlteanuZ15,BakibayevKOZ13}. Consider an
unnamed factorized representation of the projected relation, in which each tuple is an
ordered sequence of values. Treating unions as alternative productions and Cartesian
products as concatenations gives a compact CFG \(G\)~\cite{KimelfeldMN25}. If the relation
has arity \(n\), each distinct tuple corresponds to one string of length \(n\), even when
several join tuples project to it. Thus the projected \texttt{COUNT DISTINCT} equals
\(|L_n(G)|\). 

Further applications include counting distinct strings of length \(n\) that label walks
between two given vertices and satisfy a context-free path constraint~\cite{Hellings14,HecherL25},
and counting valid completions of partial strings~\cite{AmarilliMRS26}. Counting and sampling
strings generated by a CFG also support vulnerability analysis~\cite{ChuHS18} and
grammar-based testing~\cite{GodefroidKL08}.

\subparagraph*{Prior work.}
A central difficulty in \#CFG is that a string may have multiple parse
trees. Building on an algorithm for regular languages~\cite{KSM95}, Gore et al.~\cite{GoreJKSM97} gave the first approximation scheme for
\#CFG, with quasi-polynomial expected running time, by reducing the problem to
counting distinct monomials in a homogeneous multilinear \((+,\times)\)-program
\(\mathcal{P}\) of size $O(gn^3)$. Subsequently, Arenas et al.\ gave the first
FPRAS for each of \#NFA~\cite{ArenasCJR21} and \#TA~\cite{ArenasCJR21a}, the problems of counting length-\(n\) strings accepted by a
nondeterministic finite automaton and trees accepted by a tree automaton, respectively. Later on, Meel et al.\ improved the efficiency of the FPRAS for \#NFA~\cite{MeelCM24} and eventually made it practical~\cite{MeeldC25NFA} with complexity \(\tilde{O}(n^2m^3\varepsilon^{-2}\log_2(\delta^{-1}))\) for an NFA of size $m$. The key insight is to sort the NFA states in a predefined order and assign each accepted string a unique
\emph{derivation run} by choosing the first eligible predecessor at each
backward step. Thus, the algorithm can build longer strings by reusing and extending sampled prefixes, and the variance of the estimator under sample reuse can be bounded by grouping pairs of strings according to where their derivation runs first diverge, a technique also used in model counting on nondeterministic read-once branching programs~\cite{MeeldC25}. Using a similar insight for \#CFG, Meel and de Colnet~\cite{MC26CFG} applied the string-to-monomial
reduction of Gore et al.~\cite{GoreJKSM97} and assigned each monomial a derivation
tree in \(\mathcal{P}\), yielding the first FPRAS for \#CFG, with complexity \(O(g^{14}n^{57}\varepsilon^{-4}\log_2(\delta^{-1}))\).\footnote{Meel and de Colnet's analysis only gave
\(O(|\mathcal P|^{14}n^{15}\varepsilon^{-4}\log_2(\delta^{-1}))\) for the degree-\(n\) program.
The CFG reduction yields \(|\mathcal P|=O(gn^3)\), so \(|\mathcal P|^{14}n^{15}=O(g^{14}n^{57})\).} The huge exponents arise in part from the depth reduction used to control
error accumulation. Specifically, balancing \(\mathcal{P}\) to logarithmic depth yields a new
program of size \(O(|\mathcal{P}|^2)\), and processing sampled monomials
across its gates further contributes a factor of \(O(|\mathcal{P}|^{14})\) to the time complexity.

This raises a natural research question: 
\emph{Can we obtain a substantially faster FPRAS for \#CFG?} We give such an FPRAS by assigning each sampled string an individual sampling rate. The resulting estimator is unbiased for any choice of rates, so our algorithm requires no depth reduction and can choose the rates to reduce the cost of membership tests.
\begin{theorem}[\leanref{thm:main-new}]\label{thm:main-new}
For a CFG \(G\) in CNF, an integer \(n\geq2\) in unary, and parameters
\(0<\varepsilon\leq1\) and \(0<\delta\leq\frac{1}{2}\),
\(\approxCFG(G,n,\varepsilon,\delta)\) (Algorithm~\ref{alg:counter-new})
returns an estimate \(\mathsf{est}\) satisfying
\(\Prb[\mathsf{est}\in(1\pm\varepsilon)|L_n(G)|]\geq1-\delta\).
Its worst-case running time is
\(
O\!\left(g^2n^5\varepsilon^{-2}\log_2(\delta^{-1})\right)
\).
\end{theorem}

\subparagraph*{Complexity-theoretic implications.} Since \#CFG is self-reducible, Theorem~\ref{thm:main-new} also yields an almost-uniform sampler for
the strings of length \(n\) generated by a CFG~\cite{JerrumVV86,MC26CFG}. The finite-state counterpart of \#CFG is \#NFA, which counts the strings of length \(n\)
accepted by a nondeterministic finite automaton (NFA). The problem is complete for SpanL,
the class of functions that count the distinct outputs of nondeterministic logspace
transducers~\cite{AlvarezJ93}. The FPRAS for \#NFA therefore extends to all of
SpanL~\cite{ArenasCJR21}. Hecher and Lanzinger~\cite{HecherL25} showed that \#CFG plays
a similar role for spanALP, a class based on alternating logspace transducers with
polynomial-size computation trees. In particular, they proved that \#CFG is complete for spanALP under
affine polynomial-time reductions. Our algorithm can thus replace the \#CFG subroutine
in their approximation schemes.

\subparagraph*{Formalization.}
We formalized Theorem~\ref{thm:main-new} and every lemma of this paper in Lean~4 using
\href{https://www.tex2lean.com/}{Tex2Lean} software~\cite{Tex2Lean}. The formalization implements our algorithm as a
probabilistic program that counts its word operations. It proves that this program has the same
output distribution as a direct transcription of our pseudocode, and its main theorem states both
claims of Theorem~\ref{thm:main-new}: the accuracy guarantee and the bound on the number of word
operations for every outcome of the random bits. The formalization compiles without errors and
without \texttt{sorry}, and \texttt{\#print axioms} reports only the three standard axioms
\texttt{propext}, \texttt{Classical.choice} and \texttt{Quot.sound}. The icon \leanlogo{} in the
heading of a statement links to its Lean proof.

\subsection{Technical Overview}\label{sec:overview}

We first explain how our algorithm builds samples on the grammar and why it needs no depth
reduction, and then how the smaller-child length and the sample sizes \(\kappa_\ell\) make it
fast and accurate.

\IfClassLoadedTF{lipics-v2021}{\subparagraph*}{\paragraph}{Sampling on interval states.}
Following the previous FPRAS template for \#NFA of Meel and de Colnet~\cite{MeeldC25NFA}, our approach reuses
samples by keeping a sample \(S(q)\) of the strings of each state \(q\) and building it from the
samples of shorter states in a bottom-up manner. Our states are interval states \(q=(A,I)\), which pair a
nonterminal \(A\) with an interval \(I=[\alpha,\beta]\subseteq[1,n]\), and we write
\(|q|=|I|=\beta-\alpha+1\), \(L(q)=L_{|q|}(A)\) and \(N(q)=|L(q)|\). A state \(q\) is called \emph{terminal} if
\(|q|=1\) and \emph{internal} otherwise, and the root state \(q_*=(S,[1,n])\) has our desired count
\(N(q_*)=|L_n(G)|\). An internal state \(q\) has one \emph{decomposition} \(e=(A\to BC,k)\) for
each binary rule \(A\to BC\) and split position \(1\le k<|q|\) with nonempty child languages. Its children \(q_1,q_2\) pair
\(B\) and \(C\) with the first \(k\) and the last \(|q|-k\) positions of \(I\), and
\(L_e(q)=L(q_1)\cdot L(q_2)\), so \(L(q)=\bigcup_{e\in\Decomp(q)}L_e(q)\).
Algorithm~\ref{alg:overview} follows this union: each \(e\) supplies an \emph{occurrence}
\((e,w_1w_2)\) for every \(w_1\in S(q_1)\) and \(w_2\in S(q_2)\). A string can lie in several languages
\(L_e(q)\), so we fix an order \(\prec\) on \(\Decomp(q)\) and call the \(\prec\)-least \(e\) with
\(w\in L_e(q)\) the \emph{first decomposition} of \(w\). Only the occurrence from the first
decomposition of \(w\) may add \(w\) to \(S(q)\) (Line~\ref{ln:ov-test}). Following first
decompositions gives each \(w\in L(q)\) a unique \emph{derivation tree} \(\tree(w,q)\), and \(w\)
can enter \(S(q)\) only if \(w'\in S(q')\) at every node \((w',q')\) of its tree.

\begin{algorithm}[ht!]
 \newcommand{\ovmark}[1]{\tikz[remember picture,overlay]\coordinate(#1);}%
 \sbox0{Inductive case}%
 \noindent\begin{minipage}{\dimexpr\linewidth-\wd0-24pt\relax}
 \begin{algorithmic}[1]
  \FOR{\ovmark{ovBaseTop}terminal state \(q\)}
   \STATE add each \(w\in L(q)\) to \(S(q)\) with probability
    \(p(w,q)\approx\min\{1,\kappa_1/N(q)\}\)\hfill\ovmark{ovRight}\ovmark{ovBaseBot}%
  \ENDFOR
  \FOR{\ovmark{ovIndTop}internal state \(q\) by increasing \(|q|\)}
   \STATE choose a scale \(t\approx\kappa_{|q|}/N(q)\)\label{ln:ov-scale}%
   \FOR{\(e\in\Decomp(q)\) with children \(q_1,q_2\), and \(w_1w_2\in S(q_1)\cdot S(q_2)\)}
    \STATE \(a\gets\min\{t/d_e(q),\,p(w_1,q_1)p(w_2,q_2)\}\)\label{ln:ov-rate}%
    \begin{withprobability}{\(a/(p(w_1,q_1)p(w_2,q_2))\)}\label{ln:ov-coin}%
     \IF{\(e\) is the first decomposition of \(w_1w_2\)}\label{ln:ov-test}%
      \STATE add \(w_1w_2\) to \(S(q)\) with \(p(w_1w_2,q)=a\)\ovmark{ovIndBot}%
     \ENDIF
    \end{withprobability}
   \ENDFOR
  \ENDFOR
  \RETURN \(Y=\sum_{w\in S(q_*)}1/p(w,q_*)\)
 \end{algorithmic}
 \end{minipage}\hfill
 \begin{tikzpicture}[remember picture,overlay,
   ovbrace/.style={decorate,decoration={brace,amplitude=4pt}}]
  \draw[ovbrace] ([xshift=8pt,yshift=2.1ex]ovBaseTop -| ovRight)
   -- ([xshift=8pt,yshift=-0.4ex]ovBaseBot -| ovRight)
   node[midway,right=6pt] {Base case};
  \draw[ovbrace] ([xshift=8pt,yshift=1.9ex]ovIndTop -| ovRight)
   -- ([xshift=8pt,yshift=-0.9ex]ovIndBot -| ovRight)
   node[midway,right=6pt] {Inductive case};
 \end{tikzpicture}
 \caption{Overview of \hyperref[alg:core-new]{\approxCFGcore} (one repetition)}
 \label{alg:overview}
\end{algorithm}

\IfClassLoadedTF{lipics-v2021}{\subparagraph*}{\paragraph}{Unbiased counts.}
The earlier FPRAS for \#NFA~\cite{MeeldC25NFA} keeps all strings of a state
\(q\) with one common probability. Its analysis needs this probability to be close to \(1/N(q)\), so it needs an accurate estimate of \(N(q)\) at each state. We instead assign each sampled string
\(w\in S(q)\) an individual sampling rate \(p(w,q)\), and Line~\ref{ln:ov-coin} retains an
occurrence with probability \(a/(p(w_1,q_1)p(w_2,q_2))\). If \(w_1\) and \(w_2\) were
sampled independently with probabilities \(p(w_1,q_1)\) and \(p(w_2,q_2)\), then
\(w_1w_2\) would be added with probability exactly \(a=p(w_1w_2,q)\). We will keep the invariant \(\Ex\!\left[\frac{\mathbf1[w\in S(q)]}{p(w,q)}\right]=1\) for every string \(w\in L(q)\) and every state \(q\). This invariant needs the samples of the two
children to be independent, which is why our states record both interval endpoints. If states
\((A,\ell)\) ignored interval endpoints, the rule \(A\to BB\) at \(k=\ell/2\) would pair the
sample of \((B,\ell/2)\) with itself, and \(w_1w_1\) would appear in \(S(q_1)\cdot S(q_2)\)
with probability \(p(w_1,q_1)\) instead of \(p(w_1,q_1)^2\), breaking the invariant. Summing the invariant over
\(L(q_*)\) gives \(\Ex[Y]=N(q_*)\), so the estimator is unbiased. Our interval states and decompositions are analogous to
the \(+\) and \(\times\) gates of the program \(\mathcal{P}\) in~\cite{MC26CFG},
which is first balanced to logarithmic depth because each \(\times\)-gate multiplies
the estimates of its two children, making the bound on the estimation error grow exponentially
with the depth. Our per-string rates make this depth reduction unnecessary.

\IfClassLoadedTF{lipics-v2021}{\subparagraph*}{\paragraph}{Membership tests.}
Since unbiasedness holds for any order \(\prec\) and rates, we will choose \(\prec\) and rates to make the test
in Line~\ref{ln:ov-test} cheap, using the \emph{smaller-child length}
\(d_e(q)=\min\{k,|q|-k\}\) of \(e=(A\to BC,k)\). The test must check whether \(w_1w_2\) lies
in \(L_{e'}(q)\) for some \(e'\prec e\). To do so, it reuses the existing membership charts of
\(w_1\) and \(w_2\), which record the nonterminal symbols that derive each of their substrings, and
fills in the entries of the \(k(|q|-k)\le d_e(q)|q|\) substrings that cross the split.
\emph{Thus, balanced splits are the most expensive to test, and our algorithm has to retain their
occurrences least often.} The cap \(a\le t/d_e(q)\) in Line~\ref{ln:ov-rate} bounds the
expected test cost of an occurrence by the same amount at every split. The order \(\prec\), our
second use of \(d_e(q)\), lists the decompositions by decreasing \(d_e(q)\), that is, from
the midpoint outward. A test can thus scan from its split position toward the midpoint and stop
at the first earlier decomposition that generates \(w_1w_2\). 

\IfClassLoadedTF{lipics-v2021}{\subparagraph*}{\paragraph}{Scale selection.}
Line~\ref{ln:ov-scale} targets \(t\approx\kappa_\ell/N(q)\) for \(\ell=|q|\), so that \(S(q)\)
keeps about \(\kappa_\ell\) strings, but \(N(q)\) is unknown. With its own random choices, a
search tries doubling scales and returns the last one whose tests fit in a budget
proportional to \(\kappa_\ell\) (Section~\ref{sec:choose-scale}). The budget keeps the expected
size of \(S(q)\) at \(O(\kappa_\ell)\), and since the expected charge at scale \(t\) is at most
proportional to \(tN(q)\), the search rarely stops much below \(\kappa_\ell/N(q)\).

\IfClassLoadedTF{lipics-v2021}{\subparagraph*}{\paragraph}{Variance control.}
Reusing samples makes the strings of \(L(q_*)\) dependent, and the sample sizes
\(\kappa_\ell\) must handle this dependence. As in~\cite{MeeldC25NFA,MC26CFG}, the normalized
indicators of two strings \(w,w'\) are correlated only through the subtrees common to
\(\tree(w,q_*)\) and \(\tree(w',q_*)\). If the two trees share the subtree rooted at
\((w'',q'')\), then
\[
 \Ex\bigl[\mathbf1[w,w'\in S(q_*)]/(p(w,q_*)\,p(w',q_*))\bigr]\approx1/p(w'',q'')\approx d(w'',q'')N(q'')/\kappa_{|q''|}
\]
instead of \(1\), where \(d(w'',q'')\) is the smaller-child length of the first decomposition of \(w''\) at \(q''\). However, at most \(N(q_*)/N(q'')\) strings \(w'\) share this subtree with
\(w\) (Section~\ref{sec:derivation}). The factor \(N(q'')\) cancels, so each node
\((w',q')\) of \(\tree(w,q_*)\) contributes only a factor \(1+O(d(w',q')/\kappa_{|q'|})\) to
the relative second moment:
\[
 \frac{\Ex[Y^2]}{N(q_*)^2}\le\max_{w\in L(q_*)}
 \prod_{(w',q')\in\tree(w,q_*)}\Bigl(1+O\Bigl(\frac{d(w',q')}{\kappa_{|q'|}}\Bigr)\Bigr)
\]
The numerator \(d(w',q')\) is the price of the cheap rate \(t/d_e(q)\), and it adds up the
most on balanced trees. We therefore let the sample sizes \(\kappa_\ell=\lceil32n\sqrt{n/\ell}\rceil\) grow as
states get shorter, so each factor is \({1+O(d(w',q')\sqrt{|q'|}/n^{3/2})}\).
Section~\ref{sec:derivation} shows that \(\sum d(w',q')\sqrt{|q'|}=O(n^{3/2})\) on every
derivation tree, whatever its shape, so the product is bounded by a constant and
\(\Va[Y]\le N(q_*)^2/15\). Section~\ref{sec:time-complexity} shows that every interval costs
\(O(g^2n^3)\) expected operations, so a repetition takes \(O(g^2n^5)\) expected time. By averaging \(\lceil\varepsilon^{-2}\rceil\)
repetitions and taking the median of \(\lceil\log_2(\delta^{-1})\rceil\) averages, we obtain
Theorem~\ref{thm:main-new}.

\IfClassLoadedTF{lipics-v2021}{\subparagraph*}{\paragraph}{Organization.}
Section~\ref{sec:definitions} summarizes the basic preliminaries, and Section~\ref{sec:derivation} introduces derivation trees for CFGs and gives key bounds. Then, Section~\ref{sec:algorithm}
presents the algorithm with the theoretical analysis included in Sections~\ref{sec:analysis} and~\ref{sec:time-complexity}. Appendix~\ref{sec:implementation-appendix} details the word operations for chart entries, counters and storage.

\section{Preliminaries}\label{sec:definitions}

\IfClassLoadedTF{lipics-v2021}{\subparagraph*}{\paragraph}{Basic Notation.}
For a positive integer \(k\), write \([k]=\{1,\ldots,k\}\).
Empty sums and products equal \(0\) and \(1\), respectively, and we take
\(\min\varnothing=\infty\) and \(1/\infty=0\).
For \(a,b,\varepsilon\geq 0\), write \(a\in(1\pm\varepsilon)b\)
when \((1-\varepsilon)b\le a\le(1+\varepsilon)b\).
For a predicate \(P\), the indicator \(\mathbf1[P]\) equals $1$ if
\(P\) holds and $0$ otherwise. 
A string \(w\in\Sigma^*\) is a finite sequence over
\(\Sigma\), with length \(|w|\), and length-$\ell$
strings form \(\Sigma^\ell\). We write \(w_1w_2\) for concatenation,
and \(X\cdot Y=\{w_1w_2:w_1\in X,\ w_2\in Y\}\) for 
\(X,Y\subseteq\Sigma^*\). The median \(\median(x_1,\ldots,x_k)\) is defined as the
\(\lceil k/2\rceil\)-th smallest input. For \(t>0\), define
\(\round(t)=\min\{1,2^{\lfloor\log_2t\rfloor}\}\).

\IfClassLoadedTF{lipics-v2021}{\subparagraph*{FPRAS.}}{\paragraph{FPRAS}}
A fully polynomial-time randomized approximation scheme (FPRAS) for computing
a real number $f(x)$ is an algorithm that takes an input \(x\),
a relative error \(\varepsilon>0\), and a failure probability
\(0<\delta<1\) and returns an estimate
\(\mathsf{est}\) with
\(\Prb[\mathsf{est}\in(1\pm\varepsilon)f(x)]\ge1-\delta\)
in time polynomial in the size of \(x\),
\(\varepsilon^{-1}\), and \(\log_2(\delta^{-1})\).

\IfClassLoadedTF{lipics-v2021}{\subparagraph*}{\paragraph}{Context-free grammars.}
A CFG is a 4-tuple \(G=(V,\Sigma,R,S)\), where \(V\) and \(\Sigma\)
are disjoint finite sets of nonterminal and terminal symbols, \(R\)
is a finite set of production rules, and \(S\in V\) is the start symbol. In Chomsky normal form, every rule has the form \(A\to BC\)
or \(A\to a\), where \(A,B,C\in V\) and \(a\in\Sigma\). We measure its size by
\(g=|V|+|\Sigma|+|R|\) and write \(R_2\) for its binary rules (of the form \(A\to BC\)).
We write \(A \derives{G} w\) if $A$ derives \(w\) in $G$, and define \(L_\ell(A)=\{w\in\Sigma^\ell:A \derives{G} w\}\),
so \(L_n(S)=L_n(G)\).

\IfClassLoadedTF{lipics-v2021}{\subparagraph*}{\paragraph}{Interval states.}
An interval state is a pair \(q=(A,I)\) consisting of a nonterminal symbol \(A\in V\) and an interval
\(I=[\alpha,\beta]\subseteq[1,n]\) of positions
\(\alpha,\ldots,\beta\). Define \(|q|=|I|\),
\(L(q)=L_{|I|}(A)\), and \(N(q)=|L(q)|\).
A state \(q\) is \emph{terminal} if \(|q|=1\) and \emph{internal} otherwise.
The root state is \(q_*=(S,[1,n])\), so \(N(q_*)=|L_n(G)|\).
The state set
\(\mathcal Q=\{(A,[\alpha,\beta]):A\in V,\ 1\le\alpha\le\beta\le n\}\)
has size at most \(gn^2\). We call \(q\in\mathcal Q\) \emph{productive} if \(N(q)>0\) and, for
\(1\le\ell\le n\), write \(\mathcal Q_\ell=\{q\in\mathcal Q:N(q)>0,\ |q|=\ell\}\)
for the productive states of length \(\ell\).
To identify these states in \(O(gn^2)\) time, \(\mathsf{productive}(G,n)\)
computes \(E(A,\ell)=\mathbf1[L_\ell(A)\ne\varnothing]\) in increasing
order of length, testing terminal rules at length \(1\) and binary rules
with productive children at every split position thereafter.
Using these indicators, we define the decomposition set of
\(q=(A,[\alpha,\beta])\) with \(\ell=|q|>1\) by
\[
 \Decomp(q)=\{(A\to BC,k):A\to BC\in R_2,\ 1\le k<\ell,\ E(B,k)E(C,\ell-k)=1\}
\]
The decomposition \(e=(A\to BC,k)\) has children
\(q_1=(B,[\alpha,\alpha+k-1])\) and
\(q_2=(C,[\alpha+k,\beta])\). Its language is
\(L_e(q)=L(q_1)\cdot L(q_2)\), so
\(L(q)=\bigcup_{e\in\Decomp(q)}L_e(q)\).
An \emph{occurrence} at \(q\) is a pair \((e,w)\) with \(e\in\Decomp(q)\)
and \(w\in L_e(q)\). For each such occurrence, the split position \(k\) in
\(e\) determines \(w=w_1w_2\) uniquely by \(|w_1|=k\).

\section{Derivation Trees}\label{sec:derivation}

We assign each string \(w\in L(q)\) a unique derivation tree to
fix the decomposition from which the string can be sampled and identify
the sampling decisions shared with other strings. We use these trees to bound
both the number of strings whose derivation trees contain given subtrees and
the sum of the length weights in a tree.

\subsection{First Decompositions and Derivation Trees}

The smaller-child length of \(e=(A\to BC,k)\in\Decomp(q)\) is
\(d_e(q)=\min\{k,|q|-k\}\).
A split position is on the left if \(k\leq |q|/2\) and on the right otherwise.
Define the order \(\prec\) on decompositions by decreasing \(d_e(q)\),
breaking ties first by side (left before right) and then by rule order in $R$.
For \(|q|>1\), the \emph{first decomposition} of \(w\in L(q)\) is \(e=\min_{\prec}\{e'\in\Decomp(q):w\in L_{e'}(q)\}\).
If \(e=(A\to BC,k)\), write \(w=w_1w_2\) with \(|w_1|=k\) and let \(q_1,q_2\)
be its left and right child states.

The \emph{derivation tree} \(\tree(w,q)\) is the ordered tree with
root \((w,q)\) and, when \(|q|>1\), left and right children \((w_1,q_1),(w_2,q_2)\). Specifically, 
\[
 \tree(w,q)=
 \begin{cases}
 \{(w,q)\}&|q|=1\\
 \{(w,q)\}\cup\tree(w_1,q_1)\cup\tree(w_2,q_2)&|q|>1
 \end{cases}
\]
Since the two child
subtrees of an internal node lie in disjoint proper subintervals of its
interval, each state \(q'\) occurs at most once in \(\tree(w,q)\).
The tree has \(|q|\) leaves, one for each string position. Set \(d(w,q)=1\)
at a leaf and \(d(w,q)=d_e(q)\) at an internal node with first
decomposition \(e\).

\subsection{Common Subtrees and Mutations}

For \(w_1,w_2\in L(q)\), a \emph{common subtree} of their derivation trees
is a rooted ordered subtree, including all descendants of its root,
with identical string-state labels in both trees, where each state includes
its absolute interval.
The first decomposition at each internal node is fixed, so such a subtree is determined by a node \((w',q')\)
in \(\tree(w_1,q)\cap\tree(w_2,q)\).
Define \(\mathcal M(w_1,w_2,q)\) as the set of root pairs of common subtrees
that are \emph{maximal} under inclusion.
Equivalently, \(\mathcal M(w_1,w_2,q)\) consists of the common nodes with no
proper ancestor in \(\tree(w_1,q)\cap\tree(w_2,q)\).
In particular, \(\mathcal M(w,w,q)=\{(w,q)\}\).

An \emph{antichain} is a node set with no two distinct nodes related
by ancestry. The maximal common roots therefore form an antichain
in both trees and have disjoint intervals.

A \emph{parse tree} of \(w_1\in L(q)\) at \(q\) is defined like \(\tree(w_1,q)\),
except that each node \((w',q')\) with \(|q'|>1\) may take its children from any
decomposition \(e\in\Decomp(q')\) with \(w'\in L_e(q')\), not only from the first one.
Thus \(\tree(w_1,q)\) is the parse tree that always uses first decompositions.
For an antichain \(\tau\subseteq\tree(w,q)\), let \(D(q,\tau)\) be the set of strings
\(w_1\in L(q)\) that have a parse tree at \(q\) containing \(\tau\).
\Needspace{8\baselineskip}
\begin{lemma}[\leanref{lem:mutation-new}]\label{lem:mutation-new}
For every \(w\in L(q)\) and every antichain \(\tau\subseteq\tree(w,q)\),
\[
 |D(q,\tau)|\le\frac{N(q)}{\prod_{(w',q')\in\tau}N(q')}
\]
\end{lemma}

\begin{proof}
For each \(w_1\in D(q,\tau)\), fix a parse tree \(T\) of \(w_1\) at \(q\) that contains \(\tau\).
Replace the subtree of \(T\) at each \((w',q')\in\tau\) by the derivation tree at \(q'\) of
any string in \(L(q')\). Each decomposition above a replaced subtree still generates the
modified string at its node, so the result is a parse tree of a string in \(L(q)\).
Reading this string on the disjoint intervals of \(\tau\) recovers the replacement strings,
and restoring the prescribed \(w'\) on each interval recovers \(w_1\).
Thus each \(w_1\in D(q,\tau)\) gives \(\prod_{(w',q')\in\tau}N(q')\) distinct strings in
\(L(q)\), and different choices of \(w_1\) give disjoint sets of strings.
\end{proof}

\subparagraph*{Example.}
Let \(G=(\{S,A,B\},\{a,b\},R,S)\), where
\[
 R=\{S\to AB,\ S\to BB,\ A\to BA,\ B\to AA,\
       A\to a,\ A\to b,\ B\to a\}
\]
Order the binary rules as listed, and fix \(n=5\),
\(q=(S,[1,5])\), \(w_1=\mathtt{baaba}\), and \(w_2=\mathtt{babba}\). Figure~\ref{fig:canonical-trees} visualizes the tree.

A split at \(k\) assigns the first \(k\) letters to the left child.
Split positions 2 and 3 have smaller-child length two, so they precede split positions 1 and 4,
whose smaller-child length is \(1\). Breaking each tie in favor of the smaller
child on the left gives the order of split positions \(2,3,1,4\), so the first root
decompositions satisfy \(
 (S\to AB,2)\prec(S\to BB,2)\prec(S\to AB,3)\prec(S\to BB,3)
\).

The rule \(A\to BA\) gives \(L_2(A)=\{\mathtt{aa},\mathtt{ab}\}\),
so \((S\to AB,2)\) fails for both strings at the common prefix \(\mathtt{ba}\).
For \(w_1\), \((S\to BB,2)\) succeeds because \(B\to AA\) derives both
\(\mathtt{ba}\) and \(\mathtt{aba}=\mathtt{ab}\cdot\mathtt a\).
For \(w_2\), however, the same decomposition fails since splitting \(\mathtt{bba}\) into two
strings generated by \(A\) would require \(\mathtt{ba}\) or \(\mathtt{bb}\) in \(L_2(A)\).
The next decomposition, \((S\to AB,3)\), succeeds with
\(\mathtt{bab}=\mathtt{ba}\cdot\mathtt b\) derived by \(A\to BA\)
and \(\mathtt{ba}\) by \(B\to AA\).
Both root rules work at split position 3 for \(w_2\), so the rule order selects
\(S\to AB\). For \(w_1\), \((S\to AB,3)\) follows the successful
\((S\to BB,2)\). Figure~\ref{fig:canonical-trees} shows the resulting trees.

\tikzset{
 cfg node/.style={circle,draw=black,fill=white,line width=.4pt,
  minimum size=5mm,inner sep=1.5pt,font=\small},
 cfg edge/.style={draw=black,line width=.4pt},
 cfg highlight/.style={line width=2mm,line join=round},
 cfg annotation/.style={font=\small,inner sep=1pt,align=center},
 cfg terminal/.style={font=\small,inner sep=1pt}
}
\newcommand{\cfgTreeRootLabel}[1]{%
 \node[anchor=south,inner sep=0pt,font=\small] at (0,.38)
  {\(\mathtt{#1}\)\enspace{\scriptsize\([1,5]\)}};
}
\newcommand{\cfgTreeLabel}[2]{\(\mathtt{#1}\)\\[-1pt]{\scriptsize\([#2]\)}}
\newcommand{\cfgTreeHighlight}[2]{%
 \begingroup\setlength{\fboxsep}{.8pt}\colorbox{#1}{\(\mathstrut#2\)}\endgroup}
\newcommand{\cfgTreeLeafCoordinates}{%
 \coordinate (a) at (-2.2,-2.55);
 \coordinate (b) at (-1.1,-2.55);
 \coordinate (c) at (0,-2.55);
 \coordinate (d) at (1.1,-2.55);
 \coordinate (e) at (2.2,-2.55);
}
\newcommand{\cfgTreeLeaves}[2]{%
 \node[cfg node,fill=red!30] at (a) {\(A\)};
 \node[cfg node,fill=red!30] at (b) {\(A\)};
 \node[cfg node] at (c) {\(#1\)};
 \node[cfg node,fill=blue!30] at (d) {\(A\)};
 \node[cfg node,fill=green!25] at (e) {\(A\)};
 \foreach \x/\letter in {-2.2/b,-1.1/a,0/#2,1.1/b,2.2/a}
  \node[cfg terminal] at (\x,-3.03) {\(\mathtt{\letter}\)};
 \foreach \i/\x in {1/-2.2,2/-1.1,3/0,4/1.1,5/2.2}
  \node[font=\scriptsize] at (\x,-3.38) {\([\i,\i]\)};
}

\begin{figure}[ht!]
 \centering
 \begin{subfigure}{.49\linewidth}
  \centering
  \BeginAccSupp{method=escape,ActualText={Derivation tree for baaba. The left B-subtree yields ba on interval one to two at depth one. The A-leaves at positions four and five are maximal common subtrees of the two trees.}}%
  \begin{tikzpicture}[x=1cm,y=.9cm]
   \cfgTreeLeafCoordinates
   \coordinate (s) at (0,0);
   \coordinate (l) at (-1.65,-.85);
   \coordinate (r) at (.85,-.85);
   \coordinate (rl) at (.55,-1.65);
   \draw[cfg highlight,red!30] (a)--(l)--(b);
   \draw[cfg edge] (s)--(l) (s)--(r) (l)--(a) (l)--(b)
    (r)--(rl) (r)--(e) (rl)--(c) (rl)--(d);
   \node[cfg node] at (s) {\(S\)};
   \cfgTreeRootLabel{baaba}
   \node[cfg node,fill=red!30] at (l) {\(B\)};
   \node[cfg node] at (r) {\(B\)};
   \node[cfg node] at (rl) {\(A\)};
   \node[cfg annotation,anchor=east] at (-1.97,-.85)
    {\cfgTreeLabel{ba}{1,2}};
   \node[cfg annotation,anchor=west] at (1.17,-.85)
    {\cfgTreeLabel{aba}{3,5}};
   \node[cfg annotation,anchor=east] at (.23,-1.65)
    {\cfgTreeLabel{ab}{3,4}};
   \cfgTreeLeaves{B}{a}
  \end{tikzpicture}%
  \EndAccSupp{}
  \caption{\(\tree(w_1,q)\), with \(w_1=\mathtt{baaba}\).}
  \label{fig:canonical-first}
 \end{subfigure}\hfill
 \begin{subfigure}{.49\linewidth}
  \centering
  \BeginAccSupp{method=escape,ActualText={Derivation tree for babba, with a different root split position. The common B-subtree yielding ba on interval one to two occurs at depth two. Only this tree has a B-subtree yielding ba on interval four to five.}}%
  \begin{tikzpicture}[x=1cm,y=.9cm]
   \cfgTreeLeafCoordinates
   \coordinate (s) at (0,0);
   \coordinate (l) at (-.85,-.85);
   \coordinate (r) at (1.65,-.85);
   \coordinate (ll) at (-1.65,-1.65);
   \draw[cfg highlight,red!30] (a)--(ll)--(b);
   \draw[cfg edge] (s)--(l) (s)--(r) (l)--(ll) (l)--(c)
    (ll)--(a) (ll)--(b) (r)--(d) (r)--(e);
   \node[cfg node] at (s) {\(S\)};
   \cfgTreeRootLabel{babba}
   \node[cfg node] at (l) {\(A\)};
   \node[cfg node] at (r) {\(B\)};
   \node[cfg node,fill=red!30] at (ll) {\(B\)};
   \node[cfg annotation,anchor=west] at (-.53,-.85)
    {\cfgTreeLabel{bab}{1,3}};
   \node[cfg annotation,anchor=west] at (1.97,-.85)
    {\cfgTreeLabel{ba}{4,5}};
   \node[cfg annotation,anchor=east] at (-1.97,-1.65)
    {\cfgTreeLabel{ba}{1,2}};
   \cfgTreeLeaves{A}{b}
  \end{tikzpicture}%
  \EndAccSupp{}
  \caption{\(\tree(w_2,q)\), with \(w_2=\mathtt{babba}\).}
  \label{fig:canonical-second}
 \end{subfigure}
 \caption{Derivation trees at \(q=(S,[1,5])\). }
 \label{fig:canonical-trees}
 \ifdefined\Description
  \Description{Derivation trees for baaba and babba have different root split positions.
   The common B-subtree yielding ba on interval one to two occurs at depth one
   in the first tree and at depth two in the second. Only the second tree has a
   B-subtree yielding ba on interval four to five. The A-leaves at positions
   four and five are separate maximal common subtrees of the two trees.}
 \fi
\end{figure}
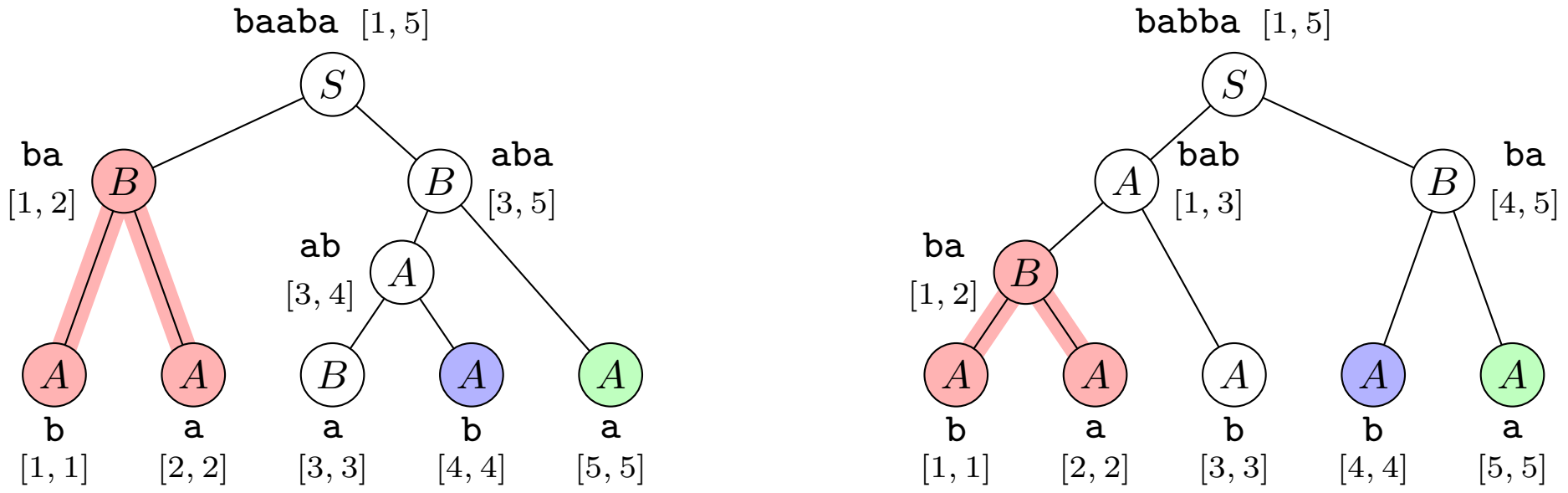

Both trees contain the \(B\)-subtree yielding \(\mathtt{ba}\) on
\([1,2]\), at depths \(1\) and \(2\), respectively, and the \(A\)-leaves
yielding \(\mathtt b\) and \(\mathtt a\) at positions \(4\) and \(5\).
Every proper ancestor state of these three common nodes, apart from \(q\), occurs in only one tree,
while the strings at the roots differ. The only other common nodes are the
two leaves inside the common prefix subtree. Hence
\[
 \mathcal M(w_1,w_2,q)=\tau
 =\{\cfgTreeHighlight{red!30}{(\mathtt{ba},(B,[1,2]))},
     \cfgTreeHighlight{blue!30}{(\mathtt b,(A,[4,4]))},
     \cfgTreeHighlight{green!25}{(\mathtt a,(A,[5,5]))}\}
\]

Although both strings end in \(\mathtt{ba}\), only the second tree has
a subtree on \([4,5]\), so the two common suffix leaves are separately
maximal. The three roots thus form an antichain with disjoint intervals.
For one of its parse trees to contain \(\tau\), a string must have
the form \(\cfgTreeHighlight{red!30}{\mathtt{ba}}\,c\,
\cfgTreeHighlight{blue!30}{\mathtt b}\cfgTreeHighlight{green!25}{\mathtt a}\). Since both choices
\(c\in\{a,b\}\) give derivation trees containing all three nodes of \(\tau\),
\(D(q,\tau)=\{\mathtt{baaba},\mathtt{babba}\}\).



\subsection{Bounding the Tree Shape}

The next lemma gives the corresponding bound on the sum of length weights
\(d(w',q')\sqrt{|q'|}\) for an arbitrary root length \(|q|\).

\begin{lemma}[\leanref{lem:tree-shape-new}]\label{lem:tree-shape-new}
For every \(w\in L(q)\),
\(
 \sum_{(w',q')\in\tree(w,q)}d(w',q')\sqrt{|q'|}\leq\frac{12}{7}|q|^{\frac{3}{2}}
\).
\end{lemma}

\begin{proof}
At a non-leaf node with child lengths \(a\leq b\), put \(s=a+b\).
The function \(f(x)=1-x^{3/2}-(1-x)^{3/2}\) is concave on \([0,1]\).
Since \(f(0)=0\) and \(f(1/2)=1-\sqrt2/2\geq7/24\), its chord gives
\(f(x)\geq 7x/12\) on \([0,1/2]\). Taking \(x=a/s\) yields
\begin{equation}\label{eq:split-inequality}
 a\sqrt{s}\leq\frac{12}{7}\left(s^{\frac{3}{2}}-a^{\frac{3}{2}}-b^{\frac{3}{2}}\right)
\end{equation}

In the following sums, \((w',q')\) ranges over \(\tree(w,q)\), with
children \((w'_1,q'_1),(w'_2,q'_2)\) when \(|q'|>1\).
Every non-root node occurs exactly once as a child, so the right-hand side
of the preceding inequality telescopes when summed over the internal nodes.
Adding \(1\) from each of the \(|q|\) leaves gives
\[
 \begin{aligned}
 \sum_{(w',q')\in\tree(w,q)}d(w',q')\sqrt{|q'|}
 \le&\; \frac{12}{7}\sum_{|q'|>1}
 \left(|q'|^{3/2}-|q'_1|^{3/2}-|q'_2|^{3/2}\right)+|q|\\
 =&\; \frac{12}{7}\left(|q|^{3/2}-\sum_{|q'|=1}|q'|^{3/2}\right)+|q|\\
 =&\; \frac{12}{7}|q|^{3/2}-\frac{5}{7}|q|
 \le\frac{12}{7}|q|^{3/2}
 \end{aligned}\qedhere
\]
\end{proof}

\FloatBarrier
\section{Algorithm}\label{sec:algorithm}
Our goal is to approximate \(N(q_*)=|L_n(G)|\), the number of distinct
strings of length \(n\) generated by \(G\), where \(q_*=(S,[1,n])\).
If \(L(q_*)=\varnothing\),
Algorithm~\ref{alg:counter-new} immediately returns \(0\). Otherwise, it runs \(n_s\)
independent cores, each with \(n_r\) independent repetitions.
In repetition \(r\in [n_r]\), the core processes
the layers \(\mathcal Q_1,\ldots,\mathcal Q_n\) bottom-up, constructing a
sample \(S_r(q)\subseteq L(q)\) at each productive state \(q\) and
recording the sampling rate \(p_r(w,q)\) of each \(w\in S_r(q)\).

The \emph{scale} \(t\) at \(q\) determines how often the sampler retains each
available occurrence. At a terminal state \(q=(A,I)\), the rules \(A\to a\)
give \(L(q)\) explicitly, so we set \(t=\kappa_1/N(q)\) and retain each string
with probability \(\round(t)\). At an internal state of length \(\ell\), we would like to use
\(t=\kappa_\ell/N(q)\), but \(N(q)\) is unknown.
We therefore choose the scale using a budget for the membership tests.
By the time the core reaches an internal state \(q\in\mathcal Q_\ell\),
it has processed the children \(q_1,q_2\) of each decomposition
\(e\in\Decomp(q)\) and can use their stored samples and sampling rates in two steps:
\begin{enumerate}
\item \(\mathsf{chooseScale}(q,r)\) uses \(S_r(q_1),S_r(q_2)\) and the sampling rates
\(p_r(w_1,q_1),p_r(w_2,q_2)\) to choose a scale \(t\).
\item \(\sample(q,t,r)\) uses \(t\), the same child samples and sampling rates, and fresh
random choices to construct \(S_r(q)\) and record \(p_r(w,q)\) for each sampled string.
\end{enumerate}
In the first step, the scan tests occurrences at successively doubled scales.
Starting with \(t=t_0\), it updates
\(t\) only after completing a stage within the local budget. As soon as the
counter exceeds the budget or the last stage finishes, the scan returns \(t\).
The second step then uses this scale to draw the stored sample.

At the root, each sampled \(w\) has weight \(1/p_r(w,q_*)\), so the sum of
these weights gives one estimate of \(N(q_*)\). Each core averages its \(n_r\)
estimates, and \(\approxCFG\) returns the median of the \(n_s\) core outputs.

To bound the worst-case running time, we allow each core
\(\theta=2^{29}g^2n^5n_r\) word operations. If the next block of operations
would exceed this limit, the core returns \(0\). We show in
Section~\ref{sec:time-complexity} that the probability of interruption is at most
\(1/240\) per core. On a word RAM with \(W=\lceil\log_2(\theta n_s gn+2)\rceil\)
bits per word, we count each indexed access, random bit, arithmetic or Boolean
operation, and comparison as one word operation.

\begin{algorithm}[ht!]
 \begin{algorithmic}[1]
  \STATE \(g\gets|V|+|\Sigma|+|R|,\quad E\gets\mathsf{productive}(G,n)\)\label{ln:counter-productivity}
  \STATE \textbf{if} \(E(S,n)=0\): \textbf{return} \(0\)\label{ln:counter-empty}
  \STATE \(n_r\gets\lceil\varepsilon^{-2}\rceil, n_s\gets\lceil\log_2(\delta^{-1})\rceil, \theta\gets2^{29}g^2n^5n_r\)\label{ln:counter-parameters}
  \STATE \(\kappa_\ell\gets\left\lceil32n\sqrt{\frac{n}{\ell}}\right\rceil\quad(\ell\in[n])\)\label{ln:counter-scales}
  \STATE \(\mathsf{est}_i\gets\approxCFGcore(G,n,n_r,\theta)\quad(i\in[n_s])\)\label{ln:counter-cores}
  \RETURN \(\median(\mathsf{est}_1,\ldots,\mathsf{est}_{n_s})\)\label{ln:counter-median}
 \end{algorithmic}
 \caption{\(\approxCFG(G,n,\varepsilon,\delta)\)}
 \label{alg:counter-new}
\end{algorithm}

\subsection{Sampling}\label{sec:sampling-new}

The local outputs of \(\sample(q,t,r)\) (Algorithm~\ref{alg:sample-new})
at scale \(t>0\) are a sample \(S_r(q)\subseteq L(q)\) and the
sampling rate \(p_r(w,q)\) of each sampled string.

At a terminal state, the sampler retains each \(w\in L(q)\) independently with
probability \(\round(t)\), while at an internal state it reads the stored samples
and sampling rates of the children. Each decomposition \(e\) with children
\(q_1,q_2\) supplies one occurrence for each \(w_1w_2\in S_r(q_1)\cdot S_r(q_2)\).
Line~\ref{ln:sample-rate} of Algorithm~\ref{alg:sample-new} assigns each such occurrence the rate
\[
 a=\min\!\left\{\round(t/d_e(q)),p_r(w_1,q_1)p_r(w_2,q_2)\right\}
\]
The sampler uses this rate in two steps.
\begin{enumerate}
\item Retain the occurrence with probability \(a/[p_r(w_1,q_1)p_r(w_2,q_2)]\)
(Line~\ref{ln:sample-retain}), independently across occurrences.
\item If the retained occurrence satisfies \(w_1w_2\notin\bigcup_{e'\prec e}L_{e'}(q)\),
add \(w_1w_2\) to \(S_r(q)\) and record \(p_r(w_1w_2,q)=a\)
(Line~\ref{ln:sample-filter}).
\end{enumerate}

\begin{algorithm}[ht!]
 \begin{algorithmic}[1]
  \STATE \(S_r(q)\gets\emptyset\)
  \IF{\(|q|=1\)}\label{ln:sample-terminal}
   \FOR{\(w\in L(q)\)}
    \STATE \((S_r(q),p_r(w,q))\gets(S_r(q)\cup\{w\},\round(t))\)
     \textbf{with probability} \(\round(t)\)\label{ln:sample-terminal-draw}
   \ENDFOR
   \RETURN \((S_r(q),\{p_r(w,q)\}_{w\in S_r(q)})\)\label{ln:sample-terminal-return}
  \ENDIF
  \FOR{\(e\in\Decomp(q)\) with children \(q_1,q_2\), and \(w_1w_2\in S_r(q_1)\cdot S_r(q_2)\)}
   \STATE \(a\gets\min\left\{
    \round\!\left(t/d_e(q)\right),
    p_r(w_1,q_1)p_r(w_2,q_2)\right\}\)\label{ln:sample-rate}
   \begin{withprobability}{\(\frac{a}{p_r(w_1,q_1)p_r(w_2,q_2)}\)}\label{ln:sample-retain}
    \STATE \textbf{if} \(w_1w_2\notin\bigcup_{e'\prec e}L_{e'}(q)\):
    \(S_r(q)\gets S_r(q)\cup\{w_1w_2\},\ p_r(w_1w_2,q)\gets a\)\label{ln:sample-filter}
   \end{withprobability}
  \ENDFOR
  \RETURN \((S_r(q),\{p_r(w,q)\}_{w\in S_r(q)})\)
 \end{algorithmic}
 \caption{\(\sample(q,t,r)\)}
 \label{alg:sample-new}
\end{algorithm}
The sampler tests the full languages \(L_{e'}(q)\) for \(e'\prec e\) in the ordered union,
so only the first decomposition can add \(w\). At the scale \(t\) chosen
in repetition \(r\), the sampling rate extends to every \(w\in L(q)\) by
\begin{equation}\label{eq:stored-probability-new}
 p_r(w,q)=
 \begin{cases}
  \round(t) & |q|=1\\[2pt]
  \min\!\left\{\round(t/d(w,q)),p_r(w_1,q_1)p_r(w_2,q_2)\right\} & |q|>1
 \end{cases}
\end{equation}
In the second case, \(w=w_1w_2\) with children \((w_1,q_1),(w_2,q_2)\) in the derivation tree. The algorithm records \(p_r(w,q)\) only for \(w\in S_r(q)\).

\IfClassLoadedTF{lipics-v2021}{\subparagraph*}{\paragraph}{Caching.}
For each stored string, the membership chart records which nonterminals generate
each substring. Write \(w_1w_2=a_1\cdots a_\ell\) and let \(k=|w_1|\) be the
split position of this occurrence. A chart entry for \(a_i\cdots a_j\) is
\emph{crossing} if \(i\le k<j\), so the substring contains letters from both
\(w_1\) and \(w_2\). For \(e'=(A\to BC,k')\prec e\), the test uses two entries because
\[
 w_1w_2\in L_{e'}(q)
 \quad\Longleftrightarrow\quad
 B \derives{G} a_1\cdots a_{k'}\ \text{ and }\ C \derives{G} a_{k'+1}\cdots a_\ell
\]
The test reads entries within either child interval from its stored chart
and computes crossing entries as needed. If both entries are true, \(e'\) rules out
\(e\) even when \(e'\) supplied no sampled pair. In the example of
Section~\ref{sec:derivation}, \((S\to AB,3)\) supplies \(\mathtt{baa}\cdot\mathtt{ba}\),
but the earlier \((S\to BB,2)\) generates \(\mathtt{ba}\cdot\mathtt{aba}\).
Here \(\mathtt{ba}=a_1a_2\) lies in the left child, while
\(\mathtt{aba}=a_3a_4a_5\) crosses the generating split position \(k=3\).

\subsection{Choosing the Sampling Scale}\label{sec:choose-scale}

The choice of scale must allow for both the number of occurrences we test and
the cost of each test. We first give the cost bound used by the scan.
For \(q=(A,I)\), define the weighted cost bound \(\bar C(q)=256(g+r_A^2)|q|^2\),
where \(r_A\) is the number of binary rules with head \(A\). For an occurrence
of \(w\) supplied by \(e\) at an internal state \(q\), let \(C_e(w)\)
count the word operations charged for constructing \(w\) from its child records
and testing membership in earlier decomposition languages. The test uses the two
stored child charts and a temporary chart for this occurrence, so both the result and \(C_e(w)\) depend
only on \(e\) and \(w\) at the fixed state \(q\).

To choose the scale at a productive internal state \(q=(A,I)\) of length \(\ell\),
Algorithm~\ref{alg:choose-scale} scans the grid
\(t_j=\kappa_\ell 2^{j-j_{\max}}\) for \(0\le j\le j_{\max}\), with
\(j_{\max}=\ell\lceil\log_2|\Sigma|\rceil\).
Since \(N(q)\le2^{j_{\max}}\), the smallest scale satisfies
\(t_0N(q)\le\kappa_\ell\). Given the child samples and sampling rates, \(\mathsf{chooseScale}\)
draws the first retained stage \(J(e,w)\) independently for each \emph{available}
occurrence \((e,w)\), that is, one whose split \(w=w_1w_2\) by \(e\) has
\(w_1\in S_r(q_1)\) and \(w_2\in S_r(q_2)\) for the children \(q_1,q_2\) of \(e\).
Each available occurrence goes into exactly one bucket, the one indexed by
\(J(e,w)\). Thus the buckets \(\hat S_{j,r}(q)\) are pairwise disjoint,
and their union through stage \(j\) satisfies
\((e,w)\in\bigcup_{j'=0}^{j}\hat S_{j',r}(q)\) iff \(J(e,w)\le j\). 

For a fixed available occurrence, write \(J=J(e,w)\). Both child sampling
rates are powers of two, so
\begin{equation}\label{eq:first-retained-stage}
 \Prb[J\le j]
 =\round\!\left(\frac{t_j}{d_e(q)p_r(w_1,q_1)p_r(w_2,q_2)}\right)
 =\min\!\left\{\frac{\round(t_j/d_e(q))}{p_r(w_1,q_1)p_r(w_2,q_2)},1\right\}
\end{equation}
Given the same child samples and sampling rates, \(\sample(q,t_j,r)\) tests \((e,w)\)
with this probability using fresh random choices. At \(t_{j_{\max}}=\kappa_\ell\),
this probability is \(1\), since \(d_e(q)\le\kappa_\ell\). 

\begin{algorithm}[ht!]
 \begin{algorithmic}[1]
  \STATE \(j_{\max}\gets\ell\lceil\log_2|\Sigma|\rceil,\quad
    \bar C(q)\gets256(g+r_A^2)\ell^2,\quad C\gets0\)\label{ln:choose-grid}
  \STATE \(t_j\gets\kappa_\ell 2^{j-j_{\max}},\quad
    \hat S_{j,r}(q)\gets\emptyset\quad(0\le j\le j_{\max}),\quad t\gets t_0\)
  \FOR{\(e\in\Decomp(q)\) with children \(q_1,q_2\), and
    \(w=w_1w_2\in S_r(q_1)\cdot S_r(q_2)\)}\label{ln:choose-pairs}
   \STATE draw \(J\) with
    \(\Prb[J\le j]=\round\!\left(\dfrac{t_j}{d_e(q)p_r(w_1,q_1)p_r(w_2,q_2)}\right)\)
    where \(j\in\{0,\ldots,j_{\max}\}\)\label{ln:choose-first-stage}
   \STATE \(\hat S_{J,r}(q)\gets\hat S_{J,r}(q)\cup\{(e,w)\}\)
  \ENDFOR
  \FOR{\(j=0,\ldots,j_{\max}\)}\label{ln:choose-scan}
   \FOR{\((e,w)\in\hat S_{j,r}(q)\)}
    \STATE \textbf{if} \(w\notin\bigcup_{e'\prec e}L_{e'}(q)\):
     \(C\gets C+\bar C(q)d_e(q)\)\label{ln:choose-canonical}
    \STATE \textbf{else}: \(C\gets C+C_e(w)\)\label{ln:choose-reject}
    \STATE \textbf{if} \(C>4\kappa_\ell\bar C(q)\):
     \textbf{return} \(t\)\label{ln:choose-stop}
   \ENDFOR
   \STATE \(t\gets t_j\)
  \ENDFOR
  \RETURN \(t\)\label{ln:choose-last}
 \end{algorithmic}
 \caption{\(\mathsf{chooseScale}(q,r)\)}
 \label{alg:choose-scale}
\end{algorithm}

The record for \((e,w)\in\hat S_{j,r}(q)\) holds \(e\) and pointers to
\(w_1,w_2\). Within each bucket, the scan visits the records in an order
fixed independently of the draws of \(J(e,w)\). On reaching a record, it
constructs \(w=w_1w_2\) and applies the same test as \(\sample\).
For a rejected occurrence, Line~\ref{ln:choose-reject} of Algorithm~\ref{alg:choose-scale}
adds \(C_e(w)\) to \(C\).
For the occurrence supplied by the first decomposition, the charge \(\bar C(q)d_e(q)\) covers \(C_e(w)\)
and accounts for the smaller-child length in the cost of its stored chart.
The scan stops as soon as \(C>4\kappa_\ell\bar C(q)\).

In each repetition of Algorithm~\ref{alg:core-new}, Line~\ref{ln:core-scale}
chooses the scale at each productive state, and Line~\ref{ln:core-stored}
draws its stored sample. After all \(n_r\) repetitions, Line~\ref{ln:core-output}
averages the root counts.

\begin{algorithm}[ht!]
 \begin{algorithmic}[1]
  \FOR{\(r\in[n_r]\)}
   \FOR{productive \(q\in\mathcal Q\) in increasing order of \(\ell=|q|\)}\label{ln:core-order}
    \STATE \(t\gets\begin{cases}
     \kappa_1/|L(q)| & \ell=1\\
     \mathsf{chooseScale}(q,r) & \ell>1
    \end{cases}\)\label{ln:core-scale}
    \STATE \((S_r(q),\{p_r(w,q)\}_{w\in S_r(q)})\gets\sample(q,t,r)\)\label{ln:core-stored}
   \ENDFOR
   \STATE \(Y_r(q_*)\gets\sum_{w\in S_r(q_*)}1/p_r(w,q_*)\)\label{ln:core-count}
  \ENDFOR
  \RETURN \(\dfrac1{n_r}\sum_{r=1}^{n_r}Y_r(q_*)\)\label{ln:core-output}
 \end{algorithmic}
 \caption{\(\approxCFGcore(G,n,n_r,\theta)\) with root \(q_*=(S,[1,n])\)}
 \label{alg:core-new}
\end{algorithm}
\section{Technical Analysis}\label{sec:analysis}
Before starting the proof, we briefly review some basic inequalities. 

\subparagraph*{Markov's inequality.}
For \(t>0\) and a nonnegative random variable \(X\), 
\(\Prb[X\ge t]\le\Ex[X]/t\).

\subparagraph*{Cantelli's inequality.}
For \(t>0\) and a random variable \(X\) of finite variance, 
\[
 \max\{\Prb[X-\Ex[X]\le-t],\Prb[X-\Ex[X]\ge t]\}
 \le\frac{\Va[X]}{\Va[X]+t^2}
\]

\begin{proposition}\label{prop:intersection-tail}
Let \(X_1,\ldots,X_k\) be independent with \(M=\median(X_1,\ldots,X_k)\), \(a\le b\) and \(\eta\le\tfrac12\).
If \(\max\{\Prb[X_i<a],\Prb[X_i>b]\}\le\eta\) for every \(i\in[k]\), then
\(
 \Prb[M\notin[a,b]]\le[4\eta(1-\eta)]^{k/2}
\).
\end{proposition}

\begin{proof}
Put \(m=\lceil k/2\rceil\) and \(B\sim\operatorname{Bin}(k,\eta)\).
For every integer \(t\), the probability that at least \(t\) estimates fall below \(a\) is at most \(\Pr[B\ge t]\), and the same bound holds for the number of estimates above \(b\).
Since \(\eta^j(1-\eta)^{k-j}\le[\eta(1-\eta)]^{k/2}\) for \(j\ge k/2\),
binomial symmetry gives
\[
 \begin{aligned}
 \Prb[M\notin[a,b]]
 &\le \Prb[B\ge m]+\Prb[B\ge k-m+1]\\
 &\le [\eta(1-\eta)]^{k/2}
 \left(\sum_{j=m}^k\binom{k}{j}+\sum_{j=0}^{m-1}\binom{k}{j}\right)
 =[4\eta(1-\eta)]^{k/2}
 \end{aligned}\qedhere
\]
\end{proof}

\subsection*{Proof of Theorem~\ref{thm:main-new}}
Fix \(i\in[n_s]\) and suppose \(N=N(q_*)>0\). We couple the \(i\)-th
core \(\mathcal C\) of Algorithm~\ref{alg:counter-new} with the same core
\(\mathcal C^*\) run without the operation limit \(\theta\), using the
same random bits for corresponding draws. Write \(\mathsf{est}_i\) and
\(\mathsf{est}_i^*\) for their respective outputs and \(\mathcal I\) for
the event that \(\mathcal C\) is interrupted.

\begin{lemma}[\leanref{lem:count-success-new}]\label{lem:count-success-new}
In \(\mathcal C^*\),
\(
 \max\!\left\{\Prb[\mathsf{est}_i^*\le(1-\varepsilon)N],
                \Prb[\mathsf{est}_i^*\ge(1+\varepsilon)N]\right\}\le\frac1{16}
\).
\end{lemma}

\begin{lemma}[\leanref{lem:budgets-new}]\label{lem:budgets-new}
The interruption event \(\mathcal I\) for \(\mathcal C\) satisfies
\(\Prb[\mathcal I]\le\frac1{240}\).
\end{lemma}

The two lemmas together give Theorem~\ref{thm:main-new}.

\begin{proof}[Proof of Theorem~\ref{thm:main-new}]
If \(N=|L_n(G)|=0\), Line~\ref{ln:counter-empty} of Algorithm~\ref{alg:counter-new} returns \(0\).
For \(N>0\), the coupling gives \(\mathsf{est}_i=\mathbf1[\mathcal I^c]\mathsf{est}_i^*\), so
Lemmas~\ref{lem:count-success-new} and~\ref{lem:budgets-new} bound each
one-sided error probability of \(\mathsf{est}_i\) by \(1/16+1/240=1/15\).
Since the \(n_s\) core outputs are independent, Proposition~\ref{prop:intersection-tail}
with \(\eta=1/15\) gives
\(\Prb[\mathsf{est}\notin(1\pm\varepsilon)N]\le(56/225)^{n_s/2}<2^{-n_s}\le\delta\).
The shared tables take \(O(gn^3)\) tasks of \(O(n+g)\) word operations each. The outputs
have a common denominator \(n_r\), so copying their \(O(n)\)-word numerators and selecting
the median with \(O(n_s)\) comparisons cost \(O(nn_s)\) word operations. With at most
\(\theta\) operations per core, the total time is
\(O(n_s\theta+g^2n^5+nn_s)=O(n_s\theta)=O(g^2n^5\varepsilon^{-2}\log_2(\delta^{-1}))\).
\end{proof}

\subsection{Probabilistic Setup}
We analyze one repetition \(r\) of \(\mathcal C^*\). We first identify exactly
which sampling decisions contribute to a joint moment. We then bound the effect of
an early stop on the second moment and use the mutation lemma to sum over strings.

We define a history as an indexed family of revealed random variables, and we say it
fixes \(X\) if their values determine \(X\).
Starting with \(\mathcal F_1=\hat{\mathcal F}_1=\varnothing\), define the histories
\[
 \begin{aligned}
 \hat{\mathcal F}_\ell
 =&\; \mathcal F_\ell\cup\{\mathsf{chooseScale}(q,r):q\in\mathcal Q_\ell\}
 &&(2\le\ell\le n)\\
 \mathcal F_{\ell+1}
 =&\; \hat{\mathcal F}_\ell\cup\{S_r(q):q\in\mathcal Q_\ell\}
 &&(1\le\ell\le n)
 \end{aligned}
\]
Thus \(\mathcal F_\ell\subseteq\hat{\mathcal F}_\ell\subseteq\mathcal F_{\ell+1}\). By \eqref{eq:stored-probability-new},
\(\mathcal F_\ell\) fixes all child samples and sampling rates, and
\(\hat{\mathcal F}_\ell\) fixes \(p_r(w,q)\) for every \(w\in L(q)\) at length \(\ell\).
Because each state reads only shorter states, we may reveal all scales at
length \(\ell\) before drawing the stored samples at that length.

For \(w\in L(q)\), define
\[
 A_r(w,q)=\frac{\mathbf1[w\in S_r(q)]}{p_r(w,q)}
 \qquad Y_r(q)=\sum_{w\in L(q)}A_r(w,q)
\]
For an internal node \((w,q)\) of length \(\ell\) with children \((w_1,q_1)\),
\((w_2,q_2)\) in its derivation tree, only its first decomposition can add \(w\).
The factor \(p_r(w,q)\) in Line~\ref{ln:sample-retain} of Algorithm~\ref{alg:sample-new}
cancels the denominator, giving
\begin{equation}\label{eq:local-descent-new}
 \Ex[A_r(w,q)\mid\hat{\mathcal F}_\ell]
 =\frac{\mathbf1[w_1\in S_r(q_1)]\mathbf1[w_2\in S_r(q_2)]}{p_r(w_1,q_1)p_r(w_2,q_2)}
 =A_r(w_1,q_1)A_r(w_2,q_2)
\end{equation}
Both sides vanish if either child string is absent. At a leaf, the inclusion
probability is \(p_r(w,q)\), so \(\Ex[A_r(w,q)]=1\).

\IfClassLoadedTF{lipics-v2021}{\subparagraph*}{\paragraph}{Common subtrees.}
Let \(\tau\) be a set of string-state pairs \((w',q')\) with \(w'\in L(q')\)
and pairwise disjoint state intervals. We define the \emph{forest of derivation trees}
with root set \(\tau\) to be the disjoint union
\(\mathcal T=\bigcup_{(w',q')\in\tau}\tree(w',q')\).

\begin{lemma}[Common subtrees, \leanref{lem:common-forests}]\label{lem:common-forests}
Let \(\mathcal T_1,\mathcal T_2\) be deterministic forests of derivation trees with root sets
\(\tau_1,\tau_2\), respectively. Let \(\mathcal M\) be the roots of their
maximal common subtrees. Then
\[
 \Ex\!\left[
   \prod_{(w,q)\in\tau_1} A_r(w,q)
   \prod_{(w,q)\in\tau_2} A_r(w,q)
 \right]
 =\prod_{(w',q')\in\mathcal M}\Ex[A_r(w',q')^2]
\]
\end{lemma}

\begin{proof}
We prove the lemma by induction on \(|\mathcal T_1|+|\mathcal T_2|\). In the base case, two empty forests give \(1\) on both sides.
In the inductive step, choose a root \((w,q)\) of maximum length \(\ell\) in
\(\tau_1\cup\tau_2\), say in \(\tau_1\). If \((w,q)\in\tau_2\), then its interval is disjoint from all other root intervals.
Each tree uses only random bits drawn within its root interval, so the left-hand side equals
\[
 \Ex[A_r(w,q)^2]\,\Ex\!\left[
 \prod_{(w',q')\in\tau_1\setminus\{(w,q)\}} A_r(w',q')
 \prod_{(w',q')\in\tau_2\setminus\{(w,q)\}} A_r(w',q')\right]
\]
The maximal common roots of the remaining forests are exactly
\(\mathcal M\setminus\{(w,q)\}\), so the induction hypothesis gives the
product on the right-hand side.

Otherwise, \((w,q)\notin\mathcal T_2\), since every non-root has length less than \(\ell\).
Given \(\hat{\mathcal F}_\ell\), shorter root indicators are fixed, and distinct
length-\(\ell\) pairs use independent fresh random bits. We may therefore replace \(A_r(w,q)\)
in the expected product by its conditional mean, \(1\) at a leaf and
\(A_r(w_1,q_1)A_r(w_2,q_2)\) otherwise by \eqref{eq:local-descent-new}.
In either case, we have replaced the tree at \((w,q)\) by its child
subtrees, with the empty forest at a leaf. Since \((w,q)\notin\mathcal T_2\),
the smaller forests have the same maximal common roots, so the induction
hypothesis gives the product on the right-hand side.
\end{proof}

\begin{lemma}[\leanref{lem:unbiased-atoms-new}]\label{lem:unbiased-atoms-new}
For \(w\in L(q)\), \(\Ex[A_r(w,q)]=1\) and \(\Ex[Y_r(q)]=N(q)\).
\end{lemma}
\begin{proof}
Take \(\tau_1=\{(w,q)\}\) and \(\tau_2=\varnothing\) in Lemma~\ref{lem:common-forests}.
The empty product then gives \(\Ex[A_r(w,q)]=1\), so summing over \(w\in L(q)\) gives \(\Ex[Y_r(q)]=N(q)\).
\end{proof}

\subsection{Scale Selection and the Second Moment}\label{sec:sampling-rates-new}

We measure the counter increments of \(\mathsf{chooseScale}\) in units of \(\bar C(q)\).
Fix an internal state \(q\in\mathcal Q_\ell\) and, for each occurrence \((e,w)\), define the normalized charge \(b_e(w)\) by
\[
 b_e(w)=
 \begin{cases}
 d_e(q)&w\notin\bigcup_{e'\prec e}L_{e'}(q)\\
 C_e(w)/\bar C(q)&\text{otherwise}
 \end{cases}
\]
The counter increment in \(\mathsf{chooseScale}(q,r)\) is therefore \(\bar C(q)b_e(w)\).

\begin{lemma}[Test and chart costs, \leanref{lem:canonical-filter-new}]\label{lem:canonical-filter-new}
Fix a productive state \(q=(A,I)\) and \(w\in L(q)\).
\begin{enumerate}
    \item If \(q\) is internal and \(e\) is the
first decomposition of \(w\), then \[\sum_{e'}\frac{C_{e'}(w)}{d_{e'}(q)}\le\bar C(q)\ \text{ and } 
\sum_{\substack{e':\,w\in L_{e'}(q)\\e\prec e'}}\frac{C_{e'}(w)}{d_{e'}(q)}\le\bar C(q)/9\] 
    \item  Constructing the stored chart for \(w\) costs at most \(128gd(w,q)|q|^2\) operations.
\end{enumerate}

\end{lemma}

We prove the lemma in Section~\ref{sec:time-complexity}. It gives
\(0\le b_e(w)\le d_e(q)\le\ell/2\). The first decomposition \(e\) contributes
\(1\) to the following sum, and the rest contribute at most \(1/9\).
\begin{equation}\label{eq:occurrence-charges}
 \sum_{e':\,w\in L_{e'}(q)}\frac{b_{e'}(w)}{d_{e'}(q)}
 =1+\frac{1}{\bar C(q)}
 \sum_{\substack{e':\,w\in L_{e'}(q)\\e\prec e'}}\frac{C_{e'}(w)}{d_{e'}(q)}
 \le 1+\frac19=\frac{10}{9}
\end{equation}

\IfClassLoadedTF{lipics-v2021}{\subparagraph*}{\paragraph}{Early stopping.}
Sums over \((e,w)\) range over \(e\in\Decomp(q)\) and \(w\in L_e(q)\).
Given \(\mathcal F_\ell\), the stages \(J(e,w)\) drawn by
Algorithm~\ref{alg:choose-scale} are independent and finite for available occurrences.
Set \(J(e,w)=\infty\) otherwise. For the children supplied by \(e\),
\eqref{eq:first-retained-stage} gives
\begin{equation}\label{eq:retention-bound}
 \Prb[J(e,w)\le j\mid\mathcal F_\ell]\le\frac{t_j}{d_e(q)}A_r(w_1,q_1)A_r(w_2,q_2)
\end{equation}
This includes unavailable occurrences, for which both sides vanish.
Define the first scale whose bucket prefix exceeds the budget by
\[
 T=\min\left\{t_j:\sum_{(e,w):\,J(e,w)\le j}b_e(w)>4\kappa_\ell\right\}
\]
If no prefix exceeds the budget, \(T=\infty\) and \(1/T=0\).

\begin{lemma}[First scale over budget, \leanref{lem:first-scale-over-budget}]\label{lem:first-scale-over-budget}
For every internal state \(q\in\mathcal Q_\ell\),
\[
 (4\kappa_\ell-\ell/2)\Ex[1/T\mid\mathcal F_\ell]
 \le\sum_{(e,w)}\frac{b_e(w)}{d_e(q)}A_r(w_1,q_1)A_r(w_2,q_2)
\]
\end{lemma}

\begin{proof}
Condition on \(\mathcal F_\ell\) and sum over available occurrences. To remove
the dependence on \(J(e,w)\), charge \((e,w)\) at the start and skip its record. Define
\[
 T_e(w)=\min\left\{t_j:b_e(w)+
    \sum_{\substack{(e',w')\ne(e,w)\\J(e',w')\le j}}b_{e'}(w')>4\kappa_\ell\right\}
\]
If \(T<\infty\), let \(j\) be the least index with
\(\sum_{J(e,w)\le j} b_e(w)>4\kappa_\ell-\ell/2\).
For each occurrence in this prefix, the modified total before bucket \(j\)
is at most \(4\kappa_\ell-\ell/2+b_e(w)\le4\kappa_\ell\).
From the end of bucket \(j\) onward, the totals agree. Hence
\(t_{J(e,w)}\le t_j\le T_e(w)=T\) throughout this prefix, giving
\[
 \frac{4\kappa_\ell-\ell/2}{T}
 \le\sum_{(e,w)}b_e(w)\frac{\mathbf1[t_{J(e,w)}\le T_e(w)]}{T_e(w)}
\]
The inequality also holds for \(T=\infty\). Given \(\mathcal F_\ell\),
\(T_e(w)\) is independent of \(J(e,w)\). Thus, on \(T_e(w)=t_j\),
\eqref{eq:retention-bound} gives
\[
 \Ex\!\left[\frac{\mathbf1[t_{J(e,w)}\le T_e(w)]}{T_e(w)}
 \,\middle|\,\mathcal F_\ell,T_e(w)\right]
 =\frac{\Prb[J(e,w)\le j\mid\mathcal F_\ell]}{t_j}
 \le\frac{A_r(w_1,q_1)A_r(w_2,q_2)}{d_e(q)}
\]
The left side is zero at \(T_e(w)=\infty\). Taking conditional expectations
in the prefix bound proves the lemma.
\end{proof}

We now use the bound on \(1/T\) to control the second moment of each
normalized indicator. The first term below uses the product of the
child sampling rates, and the second accounts for the scale returned when the scan stops early.

\begin{lemma}[Second-moment recursion, \leanref{lem:second-moment-step}]\label{lem:second-moment-step}
Let \(q\in\mathcal Q_\ell\) be internal and let \(w\in L(q)\) have children
\((w_1,q_1)\), \((w_2,q_2)\) in its derivation tree. For each occurrence \((e,w')\),
let \((w'_1,q'_1)\), \((w'_2,q'_2)\) be the children supplied by \(e\). Then
\begin{equation}\label{eq:second-moment-step}
 \begin{aligned}
 \Ex[A_r(w,q)^2]&\le\Ex[A_r(w_1,q_1)^2 A_r(w_2,q_2)^2]\\
 &\quad+\frac{4d(w,q)}{4\kappa_\ell-\ell/2}
 \sum_{(e,w')}\frac{b_e(w')}{d_e(q)}
 \Ex[A_r(w_1,q_1)A_r(w_2,q_2)A_r(w'_1,q'_1)A_r(w'_2,q'_2)]
 \end{aligned}
\end{equation}
\end{lemma}

\begin{proof}
Let \(t\) be the returned scale. If \(p_r(w,q)<p_r(w_1,q_1)p_r(w_2,q_2)\),
then \(p_r(w,q)=\round(t/d(w,q))<1\). Thus \(t<d(w,q)\le\kappa_\ell\),
so the scan crossed the budget and \(T\le2t\). 
Consequently \(1/p_r(w,q)\le2d(w,q)/t\le4d(w,q)/T\). In all cases
\[
 \frac1{p_r(w,q)}\le\frac1{p_r(w_1,q_1)p_r(w_2,q_2)}+\frac{4d(w,q)}T
\]
Since \(A_r(w,q)^2=A_r(w,q)/p_r(w,q)\), by conditioning first on
\(\hat{\mathcal F}_\ell\) and using \eqref{eq:local-descent-new}, we obtain
\[
 \begin{aligned}
 \Ex[A_r(w,q)^2\mid\mathcal F_\ell]
 &=\Ex\!\left[\frac{A_r(w_1,q_1)A_r(w_2,q_2)}{p_r(w,q)}\,\middle|\,\mathcal F_\ell\right]\\
 &\le A_r(w_1,q_1)^2 A_r(w_2,q_2)^2
 +4d(w,q)A_r(w_1,q_1)A_r(w_2,q_2)\Ex[1/T\mid\mathcal F_\ell]
 \end{aligned}
\]
Since \(\mathcal F_\ell\) fixes both child indicators, we can apply
Lemma~\ref{lem:first-scale-over-budget} to the conditional expectation of \(1/T\).
Taking expectations then gives \eqref{eq:second-moment-step}.
\end{proof}

\subsection{Joint Moments of Weighted Counts}\label{sec:joint-moments}

The four normalized indicators in the last term of \eqref{eq:second-moment-step} come from
the forests \(\mathcal T_1\) and \(\mathcal T_e(w')\) with root sets
\(\tau_1=\{(w_1,q_1),(w_2,q_2)\}\) and \(\tau_2=\{(w'_1,q'_1),(w'_2,q'_2)\}\).
Each child in \(\tau_2\) roots its own derivation tree, even when \(e\) differs from the
first decomposition of \(w'\). By Lemma~\ref{lem:common-forests}, the joint
moment depends only on the maximal common subtrees of these forests.

\IfClassLoadedTF{lipics-v2021}{\subparagraph*}{\paragraph}{Antichain weights.}
Each sum over \(\tau\) ranges over the family of antichains of the tree or forest
in its subscript, including the empty antichain with empty product \(1\).
At an internal node \((w,q)\), the sum defining its weight ranges over the
antichains of \(\tree(w,q)\) that omit the root. Writing \(\ell=|q|\), define
\begin{equation}\label{eq:sigma-antichain-new}
 \sigma(w,q)=
 \begin{cases}
  2/\kappa_1 & \ell=1\\
  \displaystyle\frac{40d(w,q)}{9(4\kappa_\ell-\ell/2)}
  \sum_{\substack{\tau\subseteq\tree(w,q)\\(w,q)\notin\tau}}
  \prod_{(w',q')\in\tau}\sigma(w',q') & \ell>1
 \end{cases}
\end{equation}
At an internal node, an antichain either consists of the root alone or is the union of an
antichain from each child. By \eqref{eq:sigma-antichain-new}, the singleton
root contributes a fixed multiple of the sum over the second case. Applying
this identity down to the leaves gives
\begin{equation}\label{eq:antichain-product}
 \sum_{\tau\subseteq\tree(w,q)}\prod_{(w',q')\in\tau}\sigma(w',q')
 =\left(1+\frac{2}{\kappa_1}\right)^{|q|}
 \prod_{\substack{(w',q')\in\tree(w,q)\\ |q'|>1}}
 \left(1+\frac{40d(w',q')}{9(4\kappa_{|q'|}-|q'|/2)}\right)
\end{equation}
Since
\(4\kappa_\ell-\ell/2\ge(128-1/2)n^{3/2}/\sqrt\ell\), we have
\[
 \frac{40d(w,q)}{9(4\kappa_\ell-\ell/2)}
 \le\frac{7d(w,q)\sqrt\ell}{192n^{3/2}}
 \qquad \frac{2}{\kappa_1}\le\frac1{16n^{3/2}}
\]
By applying \(1+x\le e^x\) at every node and using the internal-node bound
\eqref{eq:split-inequality}, we obtain
\begin{equation}\label{eq:antichain-budget-new}
 \sum_{\tau\subseteq\tree(w,q)}\prod_{(w',q')\in\tau}\sigma(w',q')
 \le\exp\!\left(\frac{|q|}{16n^{3/2}}+
 \frac7{192n^{3/2}}\cdot\frac{12}7(|q|^{3/2}-|q|)\right)
 \le e^{1/16}\le\frac{16}{15}
\end{equation}

\begin{lemma}[\leanref{lem:joint-block-new}]\label{lem:joint-block-new}
For each productive state \(q\), \(
 \Ex[Y_r(q)]=N(q)\) and \(
 \Va[Y_r(q)]\le\frac{N(q)^2}{15}
\).
\end{lemma}

\begin{proof}
For any two deterministic forests, including two copies of the same forest, we prove
\begin{equation}\label{eq:forest-antichains}
 \Ex\!\left[\prod_{(w,q)\in\tau_1} A_r(w,q)
              \prod_{(w,q)\in\tau_2} A_r(w,q)\right]
 \le \sum_{\tau\subseteq\mathcal T_1\cap\mathcal T_2}
     \prod_{(w',q')\in\tau} N(q')\sigma(w',q')
\end{equation}
We prove \eqref{eq:forest-antichains} by induction on the largest length of a common node. In the base case, for an empty intersection, both
sides equal \(1\) by Lemma~\ref{lem:common-forests}. In the inductive step, the left side
factors over the maximal common subtrees by Lemma~\ref{lem:common-forests}. The right side
factors over them as well, since their intervals are disjoint. Thus we only need to prove \eqref{eq:forest-antichains} for two copies of
one tree \(\tree(w,q)\).

At a leaf, \(\Ex[A_r(w,q)^2]=1/p_r(w,q)\le1+2N(q)/\kappa_1=1+N(q)\sigma(w,q)\).
For an internal node \((w,q)\), let
\(\mathcal T_1=\tree(w_1,q_1)\cup\tree(w_2,q_2)\) be the forest of its two
child subtrees. We bound the two terms of \eqref{eq:second-moment-step}
separately. Since every node of \(\mathcal T_1\) has length at most \(|q|-1\),
we can apply the induction hypothesis with both forests equal to \(\mathcal T_1\).
For the first term, this gives
\[
 \Ex[A_r(w_1,q_1)^2 A_r(w_2,q_2)^2]
 \le\sum_{\tau\subseteq\mathcal T_1}\prod_{(w'',q'')\in\tau}N(q'')\sigma(w'',q'')
\]
This accounts for all antichains of \(\tree(w,q)\) that omit the root.

For the second term, fix an occurrence \((e,w')\) and let
\(\mathcal T_e(w')=\tree(w'_1,q'_1)\cup\tree(w'_2,q'_2)\) be the forest
of the two children supplied by \(e\). Even if \(w'=w\), every common node
of \(\mathcal T_1\) and \(\mathcal T_e(w')\) has length at most \(|q|-1\).
The induction hypothesis with \(\mathcal T_2=\mathcal T_e(w')\) therefore gives
\[
 \Ex[A_r(w_1,q_1)A_r(w_2,q_2)A_r(w'_1,q'_1)A_r(w'_2,q'_2)]
 \le\sum_{\tau\subseteq\mathcal T_1\cap\mathcal T_e(w')}
     \prod_{(w'',q'')\in\tau}N(q'')\sigma(w'',q'')
\]

To sum this bound over occurrences, fix an antichain \(\tau\subseteq\mathcal T_1\).
If \(\tau\subseteq\mathcal T_e(w')\), joining the two child trees by \(e\)
gives a parse tree of \(w'\) at \(q\) containing \(\tau\), so \(w'\in D(q,\tau)\).
By \eqref{eq:occurrence-charges}, the occurrences of each such string have
total weight at most \(10/9\). Combining this bound with Lemma~\ref{lem:mutation-new} gives
\[
 \sum_{(e,w'):\,\tau\subseteq\mathcal T_e(w')}\frac{b_e(w')}{d_e(q)}
 \le\frac{10}{9}|D(q,\tau)|
 \le\frac{10N(q)}{9\prod_{(w'',q'')\in\tau}N(q'')}
\]
Hence, summing first over these occurrences cancels the language sizes and gives
\[
 \begin{aligned}
 &\sum_{(e,w')}\frac{b_e(w')}{d_e(q)}
 \Ex[A_r(w_1,q_1)A_r(w_2,q_2)A_r(w'_1,q'_1)A_r(w'_2,q'_2)]\\
 &\qquad\le\frac{10}{9}N(q)\sum_{\tau\subseteq\mathcal T_1}
 \prod_{(w'',q'')\in\tau}\sigma(w'',q'')
 \end{aligned}
\]
By \eqref{eq:sigma-antichain-new}, multiplying the right-hand side by
\(4d(w,q)/(4\kappa_\ell-\ell/2)\) gives \(N(q)\sigma(w,q)\).
This accounts for the only remaining antichain, \(\{(w,q)\}\), and proves
\eqref{eq:forest-antichains}.

Finally, fix \(w\) and apply \eqref{eq:forest-antichains} to the full derivation
trees \(\tree(w,q)\) and \(\tree(w',q)\). When we sum over \(w'\in L(q)\),
each antichain \(\tau\subseteq\tree(w,q)\) occurs only for strings \(w'\in D(q,\tau)\).
Thus Lemma~\ref{lem:mutation-new} and \eqref{eq:antichain-budget-new} give
\begin{equation}\label{eq:H-new}
 \Ex[A_r(w,q)Y_r(q)]
 \le\sum_{\tau\subseteq\tree(w,q)}
 \underbrace{|D(q,\tau)|\prod_{(w'',q'')\in\tau}N(q'')}_{\le N(q)}
 \prod_{(w'',q'')\in\tau}\sigma(w'',q'')
 \le\tfrac{16}{15}N(q)
\end{equation}
By summing over \(w\) and using Lemma~\ref{lem:unbiased-atoms-new}, we obtain
\(\Va[Y_r(q)]=\Ex[Y_r(q)^2]-N(q)^2\le N(q)^2/15\).
\end{proof}

\begin{proof}[Proof of Lemma~\ref{lem:count-success-new}]
Lemma~\ref{lem:joint-block-new} and independence across repetitions give
\(\Ex[\mathsf{est}_i^*]=N\) and \(\Va[\mathsf{est}_i^*]\le N^2/(15n_r)\).
Cantelli's inequality therefore bounds each tail by
\[
 \frac{\Va[\mathsf{est}_i^*]}{\Va[\mathsf{est}_i^*]+\varepsilon^2N^2}
 \le\frac1{1+15n_r\varepsilon^2}\le\frac1{16}\qedhere
\]
\end{proof}

\section{Running Time}\label{sec:time-complexity}

We first bound the expected sample size at each state and hence the expected number
of pairs of child strings that the algorithm visits. We then count the word
operations for testing these pairs and storing their membership charts,
using the operation counts and storage bounds in Appendix~\ref{sec:implementation-appendix}.

\subsection{Expected Sample Size}

Fix a repetition \(r\) of \(\mathcal C^*\) and an internal state \(q\in\mathcal Q_\ell\).
Since \(b_e(w)\le\ell/2\), the tests in \(\mathsf{chooseScale}(q,r)\) cost
at most \((4\kappa_\ell+\ell/2)\bar C(q)\), including the last increment.
The same budget does not directly bound the cost of \(\sample\), since the
sampler uses fresh random bits at the scale returned by \(\mathsf{chooseScale}\).
To compare the two costs, we bound the probability that the sampler tests
each occurrence in terms of the probability that the scan tests it.

\begin{lemma}[\leanref{lem:fresh-work}]\label{lem:fresh-work}
For the set \(\mathcal R_r(q)\) of occurrences tested by \(\sample\) at the returned scale,
\begin{equation*}
 \Ex\!\left[\sum_{(e,w)\in\mathcal R_r(q)} b_e(w)\right]\le\frac{21}{4}\kappa_\ell
\end{equation*}
\end{lemma}

\begin{proof}
Fix an available occurrence \((e,w)\). Since the test of \((e,w)\) can take
the counter above the budget, the returned scale need not be independent of
\(J(e,w)\) given \(\mathcal F_\ell\). To obtain such an independent scale,
let \(t_j\) be the scale returned by the scan without the record of \((e,w)\).
The original scan has at least as much charge at every stage, so its returned
scale is at most \(t_j\). Since \(\sample\) uses fresh random bits, \eqref{eq:first-retained-stage} gives
\[
 \Prb[(e,w)\in\mathcal R_r(q)\mid\mathcal F_\ell,j]
 \le\Prb[J(e,w)\le j\mid\mathcal F_\ell,j]
\]

If \(0<J(e,w)\le j\), the scan without \((e,w)\) completed the entire
bucket \(J(e,w)\) within budget. In particular, the budget covers all records preceding \((e,w)\) in the
original scan, including those in the same bucket. Thus the original scan reaches and tests \((e,w)\).
We count \(J(e,w)=0\) separately, since the scan can return \(t_0\)
without completing bucket \(0\). Taking expectations over \(\mathcal F_\ell\)
and \(j\), and using \(J(e,w)=\infty\) for unavailable occurrences, we obtain
\[
 \Prb[(e,w)\in\mathcal R_r(q)]\le
 \Prb[\mathsf{chooseScale}(q,r)\text{ tests }(e,w)]+\Prb[J(e,w)=0]
\]
By \eqref{eq:retention-bound} and Lemma~\ref{lem:common-forests},
\(\Prb[J(e,w)=0]\le \frac{t_0}{d_e(q)}\Ex[A_r(w_1,q_1)A_r(w_2,q_2)]=\frac{t_0}{d_e(q)}\).
Weighting by \(b_e(w)\), summing and applying \eqref{eq:occurrence-charges}, we obtain
\[
 \Ex\!\left[\sum_{(e,w)\in\mathcal R_r(q)} b_e(w)\right]
 \le 4\kappa_\ell+\ell/2+t_0\sum_{(e,w)}\frac{b_e(w)}{d_e(q)}
 \le 4\kappa_\ell+\ell/2+\tfrac{10}9 t_0N(q)
 \le\tfrac{21}{4}\kappa_\ell
\]
Here \(\ell/2\le\kappa_\ell/64\) and \(t_0N(q)\le\kappa_\ell\).
\end{proof}

At an internal state, the occurrence supplied by the first decomposition of each stored string
contributes a normalized charge of \(d(w,q)\ge1\) to the fresh call, so
\(|S_r(q)|\le\sum_{w\in S_r(q)}d(w,q)\le\sum_{(e,w)\in\mathcal R_r(q)}b_e(w)\).
At a terminal state, \(d(w,q)=1\) and
\(\Ex[|S_r(q)|]=N(q)\round(\kappa_1/N(q))\le\kappa_1\).
Lemma~\ref{lem:fresh-work} and independence on disjoint child intervals now give
\begin{equation}\label{eq:sample-budget-new}
 \Ex[|S_r(q)|]\le\Ex\!\left[\sum_{w\in S_r(q)}d(w,q)\right]\le\tfrac{21}{4}\kappa_{|q|}
 \qquad
 \Ex[|S_r(q_1)|\,|S_r(q_2)|]\le(21/4)^2\kappa_{|q_1|}\kappa_{|q_2|}
\end{equation}

\subsection{Membership Charts and Tests}
The weights \(1/d_e(q)\) in Lemma~\ref{lem:canonical-filter-new} make each
column of crossing cells count once. The order \(\prec\) ensures that
successive scans on the same side use disjoint columns.

\begin{proof}[Proof of Lemma~\ref{lem:canonical-filter-new}]
A terminal chart costs at most \(16g\) operations. Suppose \(\ell=|q|>1\).
Write \(w=a_1\cdots a_\ell\) and \(T[A,i,j]=\mathbf1[A\derives{G}a_i\cdots a_j]\).
A diagonal entry tests \(A\to a_i\in R\). For \(i<j\) we use
\begin{equation}\label{eq:chart-recurrence-new}
 T[A,i,j]=\bigvee_{A\to BC\in R_2}\ \bigvee_{i\le i'<j}
 T[B,i,i']\wedge T[C,i'+1,j]
\end{equation}
For a candidate with split \(k\), the child charts supply all cells with
\(j\le k\) or \(i>k\). The remaining cells \(i\le k<j\) are computed in a
temporary chart, by columns if \(k\le\ell/2\) and by rows otherwise.
A directory of \(\ell\) initially null pointers records the start of each
column or row as it is allocated.

For an occurrence generated at \(k\), test \(e'=(A\to BC,k')\prec e\) by
\(T[B,1,k']\land T[C,k'+1,\ell]\), starting with the preceding rules at
\(k'=k\) in the child charts. Until the first match, increase \(k'\) over
\(k<k'\le\ell/2\) for a left split or decrease it over \(\ell/2<k'<k\)
for a right split. If no decomposition on the same side matches, complete
the chart and test earlier decompositions on the other side, with the left
split first on a tie.

\IfClassLoadedTF{lipics-v2021}{\subparagraph*}{\paragraph}{Crossing cells.}
To count crossing cells when \(k>\ell/2\), reflect the coordinates by
\([i,j]\mapsto[\ell+1-j,\ell+1-i]\). Original row \(i\) becomes column
\(\ell+1-i\), so both scans can be counted by columns.
A split \(k\) is valid for \(w\) if some rule with head \(A\) generates \(w\)
at \(k\), and only the first such rule can scan beyond \(k\).
Put \(d=\min\{k,\ell-k\}\) and let \(d'\) be the smaller-child length at the
next valid split toward the midpoint on this side, or \(\ell\) if none exists.
The scan from \(k\) fills columns \(j=d+1,\ldots,d'\) in order, computing
the cells in rows \(i=d,\ldots,1\) of each column. Every crossing cell needed
by \eqref{eq:chart-recurrence-new} lies in an earlier column or in the same
column at a larger row index. Since the next scan starts at \(d'+1\) if
there is one, the column ranges are disjoint on each side.

Each of the \(d\) crossing cells in column \(j\) has weight \(1/d\) and needs one setup,
one initialization per head and, for each binary rule, one setup and at most
\(j-i\) tests. Since \(j\ge2\), \(8|V|+16\le16|V|(2j-1)\).
Productivity gives \(g\ge |V|+|R_2|+2\), so the weighted column cost is at most
\[
 \frac1d\sum_{i=1}^d\bigl(8|V|+16+|R_2|(16+32(j-i))\bigr)
 \le16(g-2)\bigl(j^2-(j-1)^2\bigr)
\]
Summing gives \(16(g-2)(d'^2-d^2)\) per scan. On the side of the first
decomposition \(e\), every rejected scan stops by \(\lfloor\ell/2\rfloor\),
since the innermost valid split supplies \(e\). The other side can reach \(\ell\).
Hence all rejected scans together spend at most
\[
 16(g-2)\bigl(\lfloor\ell/2\rfloor^2+\ell^2\bigr)\le20(g-2)\ell^2
\]
in weighted crossing costs.

\IfClassLoadedTF{lipics-v2021}{\subparagraph*}{\paragraph}{Construction and tests.}
Setup, \(\ell\) symbol copies and \(\ell\) directory initializations cost
\(32+24\ell\) per candidate. Each split supplies at most \(r_A\) candidates,
each testing at most \(r_A\) rules there, but only one can visit other splits,
with at most \(\ell\) visits costing \(32r_A+8\) each. Dropping the weights
\(1/d\le1\) bounds this cost over \emph{all} occurrences by
\[
 (\ell-1)\bigl[r_A(32+24\ell)+32r_A^2+\ell(32r_A+8)\bigr]
 \le (64r_A+8r_A^2+8)\ell^2
\]
Here \((\ell-1)(32+24\ell)\le32\ell^2\) and \(4(\ell-1)\le\ell^2\).
Using \(64r_A\le16r_A^2+64\) and \(g\ge4\) and adding only the crossing cost
of \(e\) in the second line, we obtain
\[
 \begin{aligned}
 \sum_{e':\,e\prec e'}\frac{C_{e'}(w)}{d_{e'}(q)}
 &\le (20g+24r_A^2+32)\ell^2\le28(g+r_A^2)\ell^2<\bar C(q)/9\\
 \sum_{e'}\frac{C_{e'}(w)}{d_{e'}(q)}
 &\le\bigl(28(g+r_A^2)+16(g-2)\bigr)\ell^2\le\bar C(q)
 \end{aligned}
\]

\IfClassLoadedTF{lipics-v2021}{\subparagraph*}{\paragraph}{Storage.}
Completing the crossing cells of \(e\) costs at most \(16(g-2)d(w,q)\ell^2\)
before weighting. Copying into a contiguous chart with one pointer per row
uses at most \(32\) operations per head entry, \(16\) per cell and \(16\ell+16\)
for the directory and outer loop. This adds at most
\((32|V|+16)\ell(\ell+1)/2+16\ell+16\le64g\ell^2\), giving the claimed
\(128gd(w,q)\ell^2\) bound.
\end{proof}

\subsection{Total Running Time}

\IfClassLoadedTF{lipics-v2021}{\subparagraph*}{\paragraph}{Rates and random bits.}
At length \(\ell\) we store the integer \(-\log_2 p_r(w,q)\in[0,j_{\max}]\),
where \(j_{\max}=\ell\lceil\log_2|\Sigma|\rceil\le gn<2^W\).
Indeed, \(\kappa_1/N(q)\ge1/|\Sigma|\) at a leaf and
\(t/d(w,q)\ge t_0/d(w,q)\ge2^{-j_{\max}}\) internally.
Rounding preserves this lower bound because \(2^{-j_{\max}}\) is a power of two.
The child exponents add, so induction in \eqref{eq:stored-probability-new}
gives the same bound for the child-rate product.

For an available occurrence \((e,w_1w_2)\), let \(j'\) be the first stage at
which its conditional retention probability is \(1\). Equation~\eqref{eq:first-retained-stage} gives
\[
 j'=\max\!\left\{0,\,
 j_{\max}-\left\lfloor\log_2\frac{\kappa_\ell}{d_e(q)}\right\rfloor
 +\log_2 p_r(w_1,q_1)+\log_2 p_r(w_2,q_2)\right\}
\]
We compute the floor once for each length and smaller-child length and use
the negatives of the stored exponents for the other two logarithms. Given the child samples and rates,
\eqref{eq:first-retained-stage} gives \(\Prb[J\le j]=2^{-\max\{0,j'-j\}}\).
Thus \(\mathsf{chooseScale}\) starts \(J\) at \(j'\), decrements it on each zero
bit until \(J=0\) or a \(1\) appears, and prepends the record to bucket \(J\).
At scale \(t_j\), \(\sample\) requires \(\max\{0,j'-j\}\) fresh zeros, stopping
at the first \(1\). At a terminal state, it uses the same test with the exponent
of \(\round(\kappa_1/N(q))\) tabulated by head. Each draw reads bit \(i\)
only after \(i-1\) zeros, hence at most \(\sum_{i\ge1}2^{1-i}=2\) bits in expectation.

\IfClassLoadedTF{lipics-v2021}{\subparagraph*{Visits to child pairs.}}{\paragraph{Pair visits.}}
Fix an interval of length \(\ell\) and a binary rule. Since each pass visits
each available child pair once, summing \eqref{eq:sample-budget-new} over
the split positions bounds the expected number of visits per pass by \((21/4)^2\sum_{k=1}^{\ell-1}\kappa_k\kappa_{\ell-k}\).
Since \(x\mapsto[x(\ell-x)]^{-1/2}\) is convex on \((0,\ell)\), the midpoint
inequality on the unit intervals centered at \(k=1,\ldots,\ell-1\) gives
\begin{equation}\label{eq:pair-count}
 \sum_{k=1}^{\ell-1}\kappa_k\kappa_{\ell-k}
 \le 33^2n^3\sum_{k=1}^{\ell-1}\frac1{\sqrt{k(\ell-k)}}
 \le 33^2n^3\int_0^\ell\frac{dx}{\sqrt{x(\ell-x)}}=33^2\pi n^3
\end{equation}
Here \(\kappa_k\le33n^{3/2}/\sqrt k\).
Excluding construction, tests and charts, a pair visit in \(\sample\) costs
\(128\) operations for iteration, pointers, rates, recording and checks, plus
\(16\) per bit. In \(\mathsf{chooseScale}\) allow another \(32\) each for bucket
insertion, traversal and counter operations. Thus either pass costs at most
\(128+16\cdot2+3\cdot32=256\) in expectation per pair.
By \eqref{eq:sample-budget-new}, \eqref{eq:pair-count} and \(12|R_2|\le(|R_2|+3)^2\le g^2\), all pair visits
in one repetition have a combined expected cost of at most
\[
 2\cdot256(21/4)^2|R_2|\frac{n(n-1)}2\,33^2\pi n^3
 \le\frac{256\pi}{12}(21/4)^2\,33^2g^2n^5<2^{21}g^2n^5
\]

\IfClassLoadedTF{lipics-v2021}{\subparagraph*}{\paragraph}{Tests and stored charts.}
By Lemma~\ref{lem:canonical-filter-new}, the combined cost of constructing and testing \((e,w)\)
is at most \(\bar C(q)b_e(w)\). For stored \(w\) with first decomposition
\(e\), the chart costs at most \(128g\ell^2d(w,q)\le\bar C(q)b_e(w)/2\).
The scan bound and Lemma~\ref{lem:fresh-work} thus bound the expected cost of
all tests and stored charts at \(q\) by
\[
 \bar C(q)\left(4\kappa_\ell+\ell/2+\tfrac32\cdot\tfrac{21}{4}\kappa_\ell\right)
 \le12\kappa_\ell\bar C(q)
\]
Since \(\sum_A(g+r_A^2)\le g|V|+|R_2|^2\le g^2\) and \(\kappa_\ell\ell^2\le33n^3\),
the total expected cost of internal tests and charts per repetition is at most
\[
 12\sum_{\ell=2}^n\sum_{q\in\mathcal Q_\ell}\kappa_\ell\bar C(q)
 \le12\cdot256\cdot33n^3g^2\frac{n(n-1)}2\le50688g^2n^5
\]

\begin{proof}[Proof of Lemma~\ref{lem:budgets-new}]
Let \(\mathsf{work}\) be the total charge for the uninterrupted core \(\mathcal C^*\),
including random trials, budget checks and the termination reserve.
In the bounded core \(\mathcal C\), the scan counter and each address fit in one word.
Since the sum of the \(n_r\) root counts fits in \(4n\) words, we allow
\(512n\) operations per root increment for indexing and carries and
\(512n\) per repetition for initialization and summation. By \eqref{eq:sample-budget-new}
and \(\kappa_n=32n\), this costs at most
\(512n(1+(21/4)\kappa_n)<2^{17}n^2\le2^{10}g^2n^5\) in expectation for
\(n\ge2\) and \(g\ge4\).

There are at most \(gn\) terminal trials at an expected cost of \(160\) each plus
\(16g\) per stored chart. Each internal state processes \(j_{\max}+1\le gn\)
headers at \(16\) operations each per pass. State, rule and split loops use at
most \(8g^2n^3\) blocks of \(128\) operations for setup, scale budgets and exit.
These costs sum in expectation to at most
\[
 (160+16g)gn+32g^2n^3+8\cdot128g^2n^3<2^{11}g^2n^3\le2^9g^2n^5
\]

\IfClassLoadedTF{lipics-v2021}{\subparagraph*}{\paragraph}{Setup and operation limit.}
Productivity, rule lists, parameters, and offsets use at most \(4gn^3\) setup
tasks. Binary search finds \(\kappa_\ell\) as the least integer
\(z\in[33n^2]\) satisfying \(\ell z^2\ge2^{10}n^3\), with intermediates
at most \(33^2n^5<2^W\). For each grid offset, double the smaller-child
length while the result stays at most \(\kappa_\ell\), and for each terminal
exponent, count the doublings of \(\kappa_1\) needed to reach or exceed \(N(q)\).
Each task costs at most \(128+8(n+g)\cdot32\le384(n+g)\) operations, giving
\(4gn^3\cdot384(n+g)+16<2^{11}g^2n^5\) for shared setup and the reserve.
Adding this one-time charge and the reserve to the cost of the \(n_r\)
repetitions gives the following bound per core, since \(n_r\ge1\)
and \(50688+2^{10}+2^9+2^{11}<2^{16}\).
\[
 \Ex[\mathsf{work}]\le(2^{21}+2^{16})g^2n^5n_r
\]
Every check succeeds under the coupling if \(\mathsf{work}\le\theta\).
Thus Markov's inequality and \(\theta=2^{29}g^2n^5n_r\) give
\[
 \Prb[\mathcal I]\le\Prb[\mathsf{work}>\theta]
 \le\frac{\Ex[\mathsf{work}]}{\theta}\le\frac{2^{21}+2^{16}}{2^{29}}=\frac{33}{8192}<\frac1{240}\qedhere
\]
\end{proof}

\section{Conclusion}
In this paper, we present an FPRAS for \#CFG with time complexity $O(g^2n^5\varepsilon^{-2}\log_2(\delta^{-1}))$, which significantly improves on the previous FPRAS by Meel and de Colnet~\cite{MC26CFG}, whose time complexity is $O(g^{14}n^{57}\varepsilon^{-4}\log_2(\delta^{-1}))$. Our algorithm assigns each sampled string an individual sampling rate and weights the string by the inverse of this
rate, which yields an unbiased estimator for any choice of rates and removes the need for depth reduction. Setting the
rates according to subtree lengths reduces the cost of membership tests, and sample sizes \(\kappa_\ell\) that increase
as states become shorter keep the variance bounded. \textit{The bottleneck is mainly the sample size.} Currently, our algorithm keeps about \(\kappa_\ell\ge32n\) sampled strings at each of \(O(gn^2)\) states \(q\) with length \(\ell\), and each string takes \(O(gn^2)\) operations to extend its membership chart. A derivation tree that adds one letter at a time passes through a state of every length \(\ell\), each adding about \(1/\kappa_\ell\) to the relative variance. Consequently, \(\kappa_\ell\) must be about \(n\), and every state must keep that many strings, since we do not know in advance what states such trees will use. We think that further improving the FPRAS for \#CFG requires new insights, for example, into how to adapt sample sizes to how often derivation trees use a state. We leave this for future work.
\raggedbottom
\bibliography{references}

\appendix
\section{Implementation Details}\label{sec:implementation-appendix}

\subsection{Local Costs for Membership Tests}\label{sec:canonicalfilter-appendix}

We first count the word operations used in the membership tests of Section~\ref{sec:time-complexity}. Each budget check costs \(4\) operations to compare, branch, subtract and store.
A lookup costs \(4+2+3+1=10\) for chart selection, pointer lookup, address
calculation with stride \(|V|\) and the load. Since a rule/split test uses two lookups, it costs
\(2\cdot10+2+2+4+4=32\) for two lookups, child-symbol loads, Boolean operations,
loop control and a check.

Initializing a head costs \(1+3+4=8\) for the store, loop and check.
Cell setup shares the first such check and costs \(8+4+4=16\) for allocating
and registering a row or column, setting pointers and advancing the loop.
Rule setup costs \(5+3+4+4=16\) for rule fields, cell accesses, loop setup
and the check.

Candidate setup costs \(8+12+8+4=32\) for allocation and child records, loop
bounds, chart addressing and a check. Each symbol copy or directory initialization
costs \(2+2+4+4=12\) for memory accesses, pointer advances, loop control and a check.

\subsection{Counters, Root Output and Addresses}\label{sec:operation-appendix}

Use \(W=\lceil\log_2(\theta n_s gn+2)\rceil\) bits per word and supply
\(n_r=\lceil\varepsilon^{-2}\rceil\) and \(n_s=\lceil\log_2(\delta^{-1})\rceil\)
as integers in Line~\ref{ln:counter-parameters} of Algorithm~\ref{alg:counter-new}.

Reserve \(16\) operations for entry, a failed check, resetting the allocation
and stack pointers, and returning \(0\). Before each block, allow \(4\) operations
to check and deduct its charge. Each random-bit trial is a separate block.
Including the reserve in \(\mathsf{work}\) ensures that all checks succeed
if \(\mathsf{work}\le\theta\).

To compute \(C_e(w)\), read the accumulated charge before candidate construction
and after the test, so the difference includes the budget checks for both
construction and testing. The bucket scan pays for
both reads and the update of \(C\). Since \(C\le4\kappa_\ell\bar C(q)\) before
the update and \(b_e(w)\le d_e(q)\le\kappa_\ell\), after the update we have
\[
 C\le5\kappa_\ell\bar C(q)\le5\cdot33n^2\cdot512g^2n^2<2^{17}g^2n^4<2^W
\]
Even modulo \(2^W\), the difference is exact, since \(C_e(w)\le d_e(q)\bar C(q)<2^W\).

At the root, at most \(N(q_*)\le2^{j_{\max}}\) sampled strings contribute at most
\(2^{j_{\max}}\) each, so the numerator with the common denominator \(n_r\) fits
in \(4n\) words by the bound
\[
 \sum_{r=1}^{n_r}Y_r(q_*)\le n_r2^{2j_{\max}}<2^{(2n+1)W}\le2^{4nW}
\]
Since initializing each allocated word costs at least one operation, a bounded
core, the shared tables, and the saved outputs together occupy at most
\(\theta+32gn^3+8nn_s<2\theta n_s<2^W\) words.
Copying the final numerators and selecting the outer median take \(O(nn_s)\)
operations by linear-time selection on pointers with \(O(n)\)-word comparisons.

\end{document}